\documentclass{article}

\PassOptionsToPackage{table}{xcolor}
\makeatletter\expandafter\def\csname ver@algorithmic.sty\endcsname{2099/01/01}\makeatother

\usepackage{hyperref}
\usepackage[preprint]{icml2027}
\usepackage{bfl-icml}

\usepackage{amsmath}
\usepackage{amssymb}
\usepackage{mathtools}

\usepackage{url}
\usepackage{multirow}
\usepackage{adjustbox}
\usepackage{twemojis}
\usepackage{listings}
\usepackage{algorithm}
\usepackage{algpseudocode}

\graphicspath{{./}{figures/}}
\usetikzlibrary{arrows.meta, positioning, fit, backgrounds, calc}
\usepackage{pgfplots}
\pgfplotsset{compat=1.18}

\usepackage{amsmath,amsfonts,bm}

\def\eqref#1{equation~\ref{#1}}

\def\1{\bm{1}}

\DeclareMathAlphabet{\mathsfit}{\encodingdefault}{\sfdefault}{m}{sl}
\SetMathAlphabet{\mathsfit}{bold}{\encodingdefault}{\sfdefault}{bx}{n}

\teaser{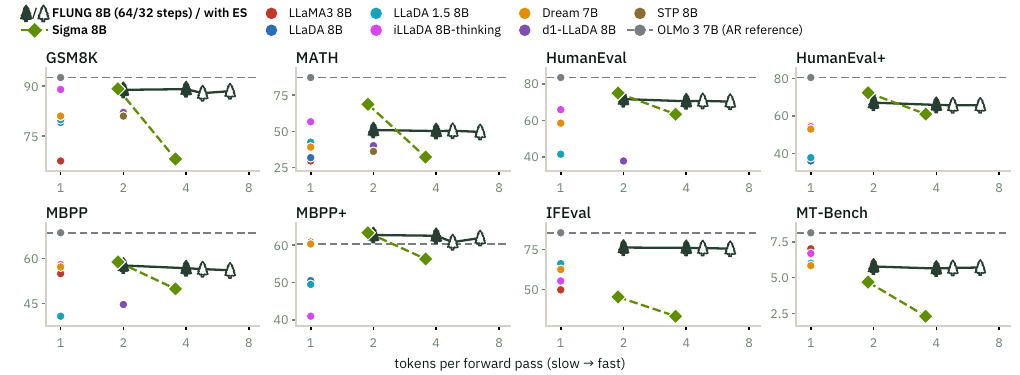}{%
  FLUNG is competitive with open-source discrete diffusion models of its size while
  generating more tokens per network forward pass. However, it still trails strong autoregressive
  models such as OLMo 3 7B on most benchmarks. ES denotes early stopping.}

\icmltitlerunning{Towards Training Your Language Flow Model from Scratch}

\begin{document}

\twocolumn[
  \icmltitle{Towards Training Your Language Flow Model from Scratch}

  \begin{icmlauthorlist}
    \icmlauthor{Adnen Abdessaied}{bfl}
    \icmlauthor{Ravichandra Addanki}{bfl}
    \icmlauthor{Axel Sauer}{bfl}
    \icmlauthor{Dustin Podell}{bfl}
    \icmlauthor{Robin Rombach}{bfl}
  \end{icmlauthorlist}

  \icmlaffiliation{bfl}{Black Forest Labs}
  \icmlcorrespondingauthor{Adnen Abdessaied}{adnen@blackforestlabs.ai}
  \icmlkeywords{flow matching, language models, diffusion}

  \vskip 0.3in
]

\printAffiliationsAndNotice{}

\begin{abstract}
    We give a scalable recipe for training language flow models from scratch, geared toward the discrete nature of language and guided by an analysis of the
    noise level at which a token becomes decodable from its noisy embedding.
    With this recipe, we train FLUNG 8B with variational flow matching on roughly 1T text tokens
    and on open-source data only.
    In a controlled comparison at 1B scale, with identical data, tokenizer and training budget, the flow
    model keeps its quality under parallel decoding far better than discrete
    diffusion.
    Our 8B model is competitive with open-source discrete diffusion baselines in mathematical reasoning, code generation and instruction following, while preserving its quality under aggressive parallel decoding.
    Furthermore, it can be distilled to reach speed-ups of up to 
    $13\times$ compared to the full model.
    The aim of this work is 
    to take language flow beyond the proof-of-concept stage and demonstrate that it is a viable option 
    for general-purpose language modeling.
    Model weights are available at
    \href{https://huggingface.co/black-forest-labs/flung-8b}{\mbox{\texttwemoji{hugs}\,FLUNG~8B}}.
\end{abstract}

\bflteaserfigure

\section{Introduction}
Diffusion and flow-based models \citep{ddpm, flow_matching} have emerged as
the de facto standard for contemporary visual generative modeling, achieving
state-of-the-art quality across a broad range of perceptual domains.
Their canonical mean-squared error (MSE) training objective, however,
implicitly imposes a Gaussian observation model on the data. While this
assumption is well matched to data that live on continuous manifolds, such as
images \citep{latent_diffusion, esser2024scaling, flux_2}, audio \citep{diffwave, audioldm, stable_audio}, 
or video \citep{video_diffusion, svd, cogvideox, hunyuanvideo}, it is fundamentally
misspecified when the underlying distribution is discrete or otherwise departs
from Gaussianity. This mismatch is most apparent when moving from continuous
signals to inherently discrete data
where samples are drawn from a categorical distribution.
To address precisely this mismatch, variational flow matching (VFM) \citep{vfm} replaced the
Gaussian observation model with a categorical one, recasting the regression
target as a distribution over discrete outcomes. 
Subsequent studies \citep{langflow, discrete_flow_maps}
extended this framework to language modeling.
Unlike autoregressive and masked discrete diffusion models,
which commit irrevocably to emitted tokens, a VFM model can continue revising \emph{every}
token in the sequence up until the final sampling step. 
Thus, it inherits the distillation machinery of continuous flows \citep{cat_flow_maps, discrete_flow_maps, lee2026flow, scaling_cfm},
enabling significant sampling speed-ups.

Despite its theoretical promise, scaling VFM to natural language remains far from
straightforward. Existing approaches have largely served as proofs of concept
rather than general-purpose language models, in part because the training
ingredients, optimization dynamics, and sampling behavior of this new model class are
still poorly understood. 
Current works typically optimize for unconditional generative perplexity and evaluate on 
narrow downstream tasks such as translation or summarization. 
Thus, it remains unclear whether language flow models can provide
the broad capabilities we expect from a modern language model, i.e., answering prompts,
following instructions, reasoning through math problems and writing code. 

The main goal of this work is to investigate whether and how language flow models can achieve such 
capabilities. 
Concretely, we show how to train flow models from
the ground up on natural language, and we deliberately restrict ourselves to an open setting.
Specifically, we train exclusively on open-source data and rely on \emph{no} external pre-trained models\footnote{We only use a standard pre-trained Qwen3 BPE tokenizer.}, 
such as pre-trained embedding weights, language encoders \citep{bert,t5} or causal models \citep{llama, qwen} for initialization.

In summary, we make the following contributions:

\begin{enumerate}
    \item We explain why a recipe carried over from image flow models fails for language, and
    give a scalable alternative geared toward the discrete nature of language.
    In particular, we characterize the decodability boundary $t^\star$ as a function of
    the embedding radius $c$ and show that pairing a small fixed radius (well below $\sqrt{d_e}$)
    with a $t^\star$-aligned noise schedule substantially improves sample quality in our setup.

    \item We distill our model into a sampler that needs $13\times$ fewer forward passes than the full model
    while still remaining competitive on all downstream benchmarks.

    \item We post-train the distilled model with offline RL (DPO) followed by online RL and use the flow map's
    cross-entropy energy as a proxy for its log-likelihood. 

    \item With this recipe, we train \textit{FLUNG}, an $8$B model\footnote{Excluding the embedding and LM-head layers.},
    from scratch on $1$T open-source tokens. It matches open-source discrete
    diffusion models across math, code, and instruction following while retaining quality 
    under aggressive parallel decoding.

    \item In a controlled comparison at 1B scale with identical data and training budget, we show that FLUNG
    keeps its quality under parallel decoding far better than masked and uniform-noise discrete diffusion.
\end{enumerate}

\section{Related Work}
\label{sec:related}
\textbf{Continuous diffusion for language.}
The idea of diffusing text in a continuous space goes back to Diffusion-LM
\citep{diffusion_lm}, CDCD \citep{continuous_diffusion} and Plaid \citep{plaid}.
Subsequent works revisited the diffusion space ranging from contextual embeddings \citep{elf} over smoothed embeddings
 \citep{smoothie} to bits of the token ID
\citep{cobit} or beliefs on the simplex \citep{sdm}. 
Other works addressed the training recipe instead.
LangFlow \citep{langflow} proposed a learnable Gumbel noise schedule and trained with 
self-conditioning \citep{self_conditioning}, whereas RePlaid \citep{replaid} showed that continuous
diffusion scales competitively with discrete diffusion.
One of the major attractions of continuous diffusion is that it can be distilled into flow maps
\citep{cat_flow_maps, discrete_flow_maps}, which learn to jump directly between timesteps and
thus promise larger sampling speed-ups.

Very recently and concurrently with our work, Sigma \citep{sigma} scaled
continuous diffusion over learned token embeddings to 8B parameters.
However, they warm-started from a pre-trained autoregressive model and trained with an auxiliary autoregressive loss.
Moreover, their diffusion loss was a mean-squared error that is prone to collapsing the 
token embeddings \citep{langflow}.
Indeed, they observed a collapse to a few effective dimensions and countered it with a uniformity regularizer, adding
complexity to training.
In contrast, FLUNG has a simpler objective and is trained from scratch with a cross-entropy loss at
every noise level, which is the natural choice for categorical data.
Apart from this effort, prior models trained from scratch remained small
\citep{scaling_cfm}, and larger ones such as TESS~2 \citep{tess2} were adapted from autoregressive models.

\textbf{Normalized embeddings.}
It is common practice in continuous language models to normalize the token embeddings.
For instance, LangFlow \citep{langflow} and RePlaid \citep{replaid} length-normalized the
embeddings, and Spherical Flows \citep{spherical_flows} and S-FLM \citep{sflm}
ran the whole process on the unit sphere.
We show that normalization alone is not enough and find that under Gaussian noise, the
radius of the embeddings sets how hard denoising is and is thus a critical hyperparameter 
for model performance.

\textbf{Reinforcement learning for diffusion models.}
A known challenge for reinforcement learning with diffusion models is that they do not have a tractable log-likelihood
that preference optimization \citep{dpo} and policy-gradient methods such as GRPO \citep{grpo} rely on.
As a workaround, masked diffusion methods use tractable likelihood proxies or variational estimates.
Specifically, d1 \citep{d1} estimates per-token log-probabilities from one forward pass with a randomly masked prompt.
Moreover, LLaDA 1.5 \citep{llada15} reduces the variance of the ELBO for DPO by optimally allocating the Monte Carlo budget.
Finally, wd1 \citep{wd1} avoids likelihood ratios by only computing the estimate for the current
policy, and SPG \citep{spg} combines a lower and an upper bound depending on the sign of the advantage.
On the other hand, for continuous modalities, Diffusion-DPO \citep{diffusion_dpo} uses the denoising loss as a
likelihood proxy, whereas Flow-GRPO \citep{flow_grpo} turns the sampler into an SDE whose steps are Gaussian
actions with a tractable likelihood. 
Computing a masking ELBO for a language flow model is somewhat out of distribution, and using its categorical
readout in one pass proved more stable than per-step SDE likelihoods. 
We therefore follow d1~\citep{d1} and estimate the log-likelihood of an answer from a single readout of the model and use this estimate for both offline and online RL.

\textbf{Discrete diffusion and autoregressive models.}
Autoregressive models \citep{llama, qwen, olmo2} remain the reference for general-purpose language modeling
with the major limitation of generating one token at a time.
Discrete diffusion relaxes this constraint by learning to generate multiple tokens in parallel. 
During training, it corrupts the tokens themselves (either by masking them with a dedicated mask token 
\citep{d3pm, sedd, mdlm} or by replacing them with a random token from the vocabulary \citep{udlm, duo}).
LLaDA \citep{llada} and Dream \citep{dream} scaled masked diffusion to 7B--8B
parameters, and block diffusion \citep{block_diffusion} bridged the two paradigms by denoising blocks
in a semi-autoregressive manner. 
Fast-dLLM \citep{wu2025fastdllm} made parallel decoding practical by committing every sufficiently confident position at each step. 
Our language flow model keeps the block structure but uses a continuous noise spectrum instead 
and is less sensitive to more aggressive parallel decoding than the discrete case.

\section{Background: VFM for Language Modeling}
\label{sec:vfm}
\textbf{Setup.}
We embed tokens $w = (w^1, \dots, w^L) \in \mathcal{V}^L$, where $\mathcal{V} = \{1, \dots, |\mathcal{V}|\}$ 
denotes the vocabulary, into a
continuous representation space using a learned embedding table
$e : \mathcal{V} \to \mathbb{R}^{d_e}$ and stack their embeddings per position
into the clean state,
\begin{equation}
  \begin{gathered}
  x_0 = e(w) = \big(e(w^1), \dots, e(w^L)\big) \in \mathbb{R}^{L \times d_e}, \eqbr x_0^l = e(w^l) \in \mathbb{R}^{d_e}.
  \end{gathered}
\end{equation}
Similarly to flow matching for continuous manifolds, we seek to learn a denoising
model $f_\theta$ that can invert the noising process and transport noise
$\varepsilon \sim p_{1} = \mathcal{N}(0, I)$ to a data point
$x_0 \sim p_0 = p_{\textrm{data}}$.

\ifbflicml\begin{figure}[t]
\centering
\includegraphics[width=\ifbflicml 0.95\textwidth\else\textwidth\fi]{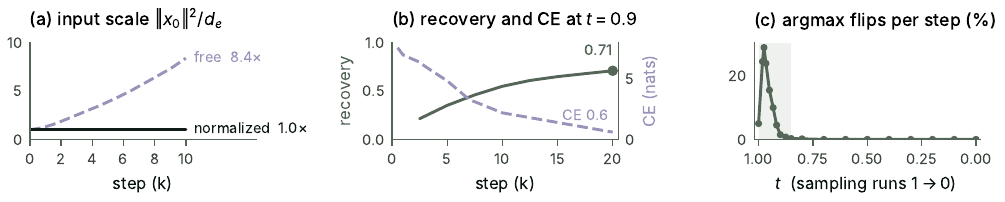}
\caption{\textbf{The failure case.} \textbf{(a)}~Squared embedding norms grow $8\times$;
normalization keeps them fixed. \textbf{(b)}~Recovery at $t = 0.9$ rises to $0.71$
as the CE collapses. \textbf{(c)}~Argmax flips only for
$t > 0.85$.}
\label{fig:failure}
\end{figure}
\fi
\textbf{Noising process.}
We use the linear (rectified-flow) path \citep{rectified_flow, flow_matching} that interpolates between the
clean state $x_0$ and Gaussian noise $\varepsilon$ given by
\begin{equation}
  x_t = (1 - t)\,x_0 + t\,\varepsilon, \qquad
  \varepsilon \sim \mathcal{N}(0, I), \quad t \in [0, 1].
  \label{eq:prelim-path}
\end{equation}
Thus, the noising process can be written in a closed form as the likelihood
\begin{equation}
  q\!\left(x_t \mid w\right)
  \;=\; \mathcal{N}\!\big(x_t;\; (1 - t)\,e(w),\; t^2 I\big).
  \label{eq:diff-likelihood}
\end{equation}

\textbf{Denoising process.}
To generate, we need to invert the corruption. By Bayes' rule, the denoising posterior is
\begin{equation}
  p(w \mid x_t) \;\propto\;
  {p_\text{data}(w)} {q(x_t \mid w)}.
  \label{eq:joint-posterior}
\end{equation}

Variational flow matching \citep{vfm} recasts flow matching
\citep{flow_matching} as variational inference by fitting a variational approximation
$p_\theta(w \mid x_t, t)$ to the denoising posterior of \autoref{eq:joint-posterior}. 
For discrete text, the natural family is \emph{categorical} per position.
Thus, we use a bidirectional denoiser $f_\theta$ that reads the noised state $x_t$ and the time $t$ and emits per-position
logits defining
\begin{equation}
  \begin{gathered}
  p_\theta(w \mid x_t, t) = \prod_{l=1}^{L} p_\theta^l(w^l \mid x_t, t), \quad
  p_\theta^l = \mathrm{Cat}\big(\bm{\phi}_\theta^l\big), \eqbr
  \bm{\phi}_\theta^l = \mathrm{softmax}\!\left(f_\theta(x_t, t)^l\right) \in \Delta^{|\mathcal{V}|-1}.
  \end{gathered}
  \label{eq:prelim-meanfield}
\end{equation}
The family is trained with the cross-entropy loss to predict the clean
tokens from the noised state, i.e.,
\begin{equation}
  \mathcal{L}_{\mathrm{CE}}(\theta) = - \mathbb{E}_{t,\, w,\, \varepsilon}
  \left[ \sum_{l=1}^{L} \log p_\theta^l(w^l \mid x_t, t) \right],
  \label{eq:prelim-ce}
\end{equation}
where $t$ is drawn from a noise schedule $\pi$ and $\varepsilon \sim
\mathcal{N}(0, I)$.

\textbf{The mean velocity.}
The bridge from the learned posterior back to a generative process is
its \emph{mean}. The categorical readout induces an expected clean state given by
\begin{equation}
  \begin{gathered}
  \hat{x}_0 = \mathbb{E}_{p_\theta}\!\left[e(w) \mid x_t\right], \quad
  \hat{x}_0^l = \sum_{v \in \mathcal{V}} p_\theta^l(v \mid x_t, t)\, e(v).
  \end{gathered}
  \label{eq:prelim-xhat}
\end{equation}
Eliminating
$\varepsilon$ from \autoref{eq:prelim-path} 
and differentiating gives the marginal velocity that
transports noise to data
\begin{equation}
  v_\theta(x_t, t) = \frac{x_t - \hat{x}_0(x_t, t)}{t}.
  \label{eq:prelim-velocity}
\end{equation}
To generate, we draw
$x_1 \sim \mathcal{N}(0, I)$ and integrate the probability-flow ODE
$\mathrm{d}x_t/\mathrm{d}t = v_\theta(x_t, t)$ backward from $t = 1$ to
$t = 0$.
At the last step, we decode each position by $w^l = \arg\max_{v} p_\theta^l(v \mid x_t, t)$.

\textbf{Architecture.}
Our denoiser $f_\theta$ is a standard diffusion transformer (DiT \citep{dit}) that receives the noise level $t$
through adaptive layer normalization in every block.

\section{Method}
\label{sec:recipe}
\textbf{Experimental setup.}
All experiments in this section use a DiT with $360$M parameters trained on
about $10.5$B tokens of FineWeb-Edu \citep{fineweb}, with $12$ layers of width
$d_{\mathrm{model}} = d_e = 768$ and the Qwen3 tokenizer \citep{qwen} whose vocabulary has $|\mathcal{V}| = 151{,}936$ tokens.
We adopt self-conditioning from prior work \citep{self_conditioning, langflow} 
with probability $p = 0.5$ during training. 
For evaluation, we use
MAUVE \citep{mauve} on $2{,}000$ unconditional samples, against $2{,}000$
held-out FineWeb-Edu examples. 
Where MAUVE cannot separate two variants, we fall back to
generative perplexity (gen-PPL).
As in prior work, both metrics use GPT-2 Large \citep{gpt2} as the judge. We refer to \autoref{app:training}
and \autoref{app:eval} for more details about our setup.
\subsection{Failure Case Analysis}
\label{sec:exp-collapse}
We start from a training setup inherited directly from image diffusion \citep{esser2024scaling} where we
draw the flow time $t$ from the logit-normal distribution $t = \sigma(z)$ with
$z \sim \mathcal{N}(0, 1)$. 
Furthermore, we place no constraint on the learned embedding table as is common practice in 
standard language-model training.

\textbf{The embedding norms explode.}
As shown in \autoref{fig:failure}a, the squared norm of the embedding rows grows $8\times$ 
when left unconstrained.
Since the likelihood (\autoref{eq:diff-likelihood})
and the posterior (\autoref{eq:joint-posterior}) are both defined relative to the
embedding geometry, inflating row norms raises the model's effective
signal-to-noise ratio 
at \emph{every} step $t$ and, thus, makes the noisy input trivially decodable.

\textbf{The cross-entropy collapses.}
As a result, token recovery, i.e., the fraction of noised positions whose readout
$\arg\max_v p_\theta^l(v \mid x_t, t)$ equals the clean token, reaches $\approx\!0.71$ at $t = 0.9$, i.e., on inputs that are almost pure noise
(\autoref{fig:failure}b). 
The cross-entropy at the same noise level falls from
$7.6$ to $0.6$, which leads to the categorical task providing little gradient over most of the noise range.
\ifbflicml\else\begin{figure}[t]
\centering
\includegraphics[width=\ifbflicml 0.95\textwidth\else\textwidth\fi]{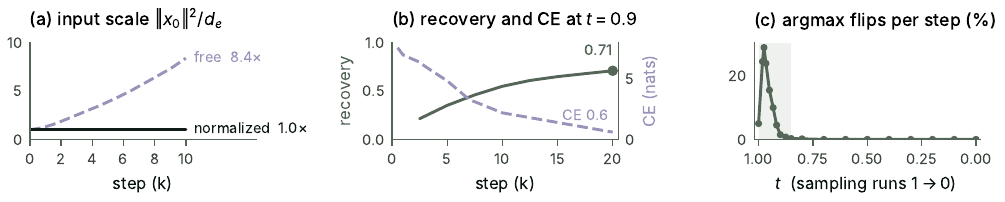}
\caption{\textbf{The failure case.} \textbf{(a)}~Squared embedding norms grow $8\times$;
normalization keeps them fixed. \textbf{(b)}~Recovery at $t = 0.9$ rises to $0.71$
as the CE collapses. \textbf{(c)}~Argmax flips only for
$t > 0.85$.}
\label{fig:failure}
\end{figure}
\fi

\textbf{Sampling locks in early.}
At generation, the high signal-to-noise ratio shows up as premature
commitment.
As shown in \autoref{fig:failure}c, the fraction of positions
whose $\arg\max$ changes between consecutive Euler steps spikes in a narrow band
near $t = 1$ and is essentially zero for $t < 0.85$.

\subsection{Normalizing the Embeddings}
\label{sec:exp-norm}
To prevent the failure case, we keep the embeddings learned but normalize them so
that they cannot grow uncontrollably. The embedding remains a learned table of
width $d_e = d_{\mathrm{model}}$ but rescaled to the typical norm of a standard 
Gaussian sample in $d_e$ dimensions, giving
\begin{equation}
  e(v) \;=\; \sqrt{d_e}\;\frac{\tilde{e}(v)}{\lVert \tilde{e}(v) \rVert_2},
  \qquad \tilde{e}(v) \in \mathbb{R}^{d_e}\ \text{learned},
  \label{eq:embed-norm}
\end{equation}
with rows initialized uniformly on the unit sphere. This is the intuitive choice 
of CDCD \citep{continuous_diffusion} and LangFlow \citep{langflow}.
The normalization enforces $\lVert x_0^l \rVert = \sqrt{d_e}$
throughout training, so the model can no longer buy signal-to-noise ratio by
growing its embeddings as illustrated in \autoref{fig:failure}a.

\bflunboxednextfloat
\begin{figure}[t]
\noindent\makebox[\textwidth][c]{%
\begin{bflpanel}[width=\dimexpr0.4496\textwidth-0.4496\dimexpr22pt\relax+16pt\relax, equal height group=fig34]
\centering
\includegraphics[width=\linewidth]{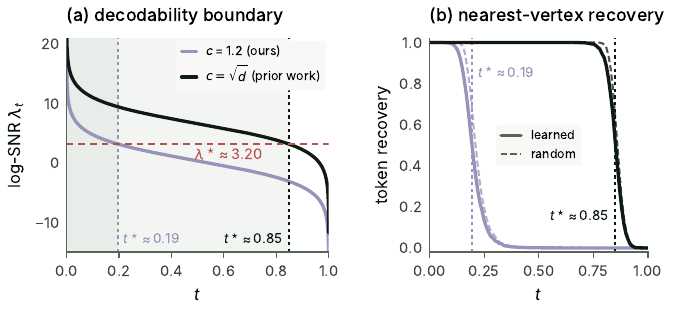}
\captionsetup{justification=raggedright,singlelinecheck=false}
\caption{\textbf{Decodability boundary.} \textbf{(a)}~Shaded area is trivially decodable. \textbf{(b)}~Nearest-vertex token recovery for learned and random unit embeddings.}
\label{fig:snr-tstar}
\end{bflpanel}\hspace{6pt}%
\begin{bflpanel}[width=\dimexpr0.5504\textwidth-0.5504\dimexpr22pt\relax+16pt\relax, equal height group=fig34]
\centering
\includegraphics[width=\linewidth]{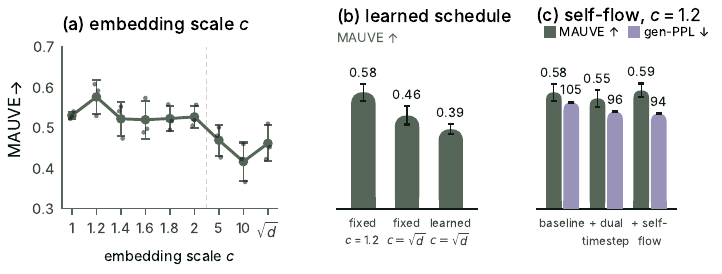}
\caption{All values are over three sampling seeds. \textbf{(a)}~MAUVE~$\uparrow$ against
the embedding scale $c$. \textbf{(b)}~MAUVE~$\uparrow$ for the fixed and the learned noise schedule.
\textbf{(c)}~MAUVE~$\uparrow$ and gen-PPL~$\downarrow$ for self-flow with $c = 1.2$.}
\label{fig:ablations}
\end{bflpanel}}%
\end{figure}

\subsection{Scaling the Embeddings}
\label{sec:exp-scale}
LangFlow \citep{langflow} fixes the scale to $\sqrt{d_e}$ and RePlaid \citep{replaid} uses unit-norm
rows with a learned noise schedule.
In contrast, spherical approaches such as Spherical Flows~\mbox{\citep{spherical_flows}} and S-FLM~\mbox{\citep{sflm}} use
non-Gaussian noise
on the unit sphere. 
Instead, we question the scale $\sqrt{d_e}$ under Gaussian noise.
Specifically, we replace it by a free
constant $c > 0$ in \autoref{eq:embed-norm} such that $\lVert x_0^l \rVert = c$, and derive a decodability
boundary $t^\star$ as a function of $c$. 

\textbf{The decodability boundary.}
Our proposition is based on the observation that if we decode a noisy position to its 
nearest vertex, we can recover the clean token as long as the signal $(1 - t)\,c$ outweighs 
the scaled noise $t\,\varepsilon$ along the strongest of the $|\mathcal{V}| - 1$ 
competing directions. 
Proposition~\ref{prop:tstar} locates the noise level $t^\star$ at which the two balance.
Below $t^\star$ the noisy input alone determines the token, and above it the language prior must supply it.

\begin{proposition}{Decodability boundary}{tstar}
We consider a position whose clean token is $v^\star \in \mathcal{V}$. By using
$u_v = \tilde{e}(v) / \lVert \tilde{e}(v) \rVert_2$ for the unit embedding rows, we can 
write the clean state as $x_0 = c\,u_{v^\star}$ and the noisy state at level $t$ as
$x_t = (1 - t)\,c\,u_{v^\star} + t\,\varepsilon$, with $\varepsilon \sim \mathcal{N}(0, I_{d_e})$.
Further, we suppose that (1) the rows $u_v$ behave like independent random directions in $\mathbb{R}^{d_e}$,
(2) $2 \ln |\mathcal{V}| < d_e$, and (3) we decode to the nearest vertex, $\hat{v} = \arg\max_{v} \langle x_t, u_v \rangle$.
Then, to leading order in $|\mathcal{V}|$, decoding recovers the clean token ($\hat{v} = v^\star$) at every noise level below $t^\star$
and fails at every level above it, where
\begin{equation}
  t^\star = \frac{1}{1 + r^\star / c},
  \qquad
  r^\star = \sqrt{2 \ln |\mathcal{V}|}
  \left(1 - \frac{2 \ln |\mathcal{V}|}{d_e}\right)^{-1/2}.
  \label{eq:bayes-tstar}
\end{equation}
Equivalently, decoding succeeds exactly when the log-SNR
$\lambda_t = 2 \ln\!\big((1 - t)\,c / t\big)$ exceeds $\lambda^\star = 2 \ln r^\star$, a
threshold that does not depend on $c$.
\end{proposition}

\noindent We refer to \autoref{app:tstar} for the proof. 
Note that $d_e$ barely moves $t^\star$.
Therefore, the same scale applies to a wide range of embedding dimensions.
As shown in \autoref{fig:snr-tstar}a, for our setup, the intuitive
choice $c = \sqrt{d_e}$ places the boundary at $t^\star \approx 0.85$, whereas $c = 1.2$ places it at $t^\star \approx 0.19$.
\autoref{fig:snr-tstar}b verifies the prediction by decoding noisy embeddings to their nearest vertex.
For both scales, recovery collapses within a narrow band around $t^\star$, both for random unit rows and the learned ones (\autoref{app:tstar}).
Thus, similarly to the unconstrained case, $c = \sqrt{d_e}$ only leaves a narrow band of informative training signal concentrated in $[t^\star,1]$.

\textbf{Moving the training mass.}
The capacity-hungry regime, where
the readout must fuse partial evidence with the language prior, is the band at and
above $t^\star$. We therefore draw $t$ from a logit-normal body centered there,
mixed with two thin uniform tails
\begin{equation}
  t \sim \alpha_{\mathrm{b}}\, \sigma\big(\mathcal{N}(\mu, s^2)\big)
  + \alpha_{\mathrm{hi}}\, \mathcal{U}[t_{\mathrm{hi}}, 1]
  + \alpha_{\mathrm{lo}}\, \mathcal{U}[0, t_{\mathrm{lo}}],
  \label{eq:noise-schedule}
\end{equation}
where $\alpha_{\mathrm{b}} = 1 - \alpha_{\mathrm{hi}} - \alpha_{\mathrm{lo}}$ is the weight of the body.
In \autoref{app:schedule}, we detail how we shift the body with $t^\star$ when $c$ changes
and give the exact schedule hyperparameters we used.
In our preliminary experiments, we observed that the tails gave a small improvement,
so we decided to keep them for our final schedule.
With $c = 1.2$ and this schedule, token recovery at $t = 0.9$ stays at $\approx\!0.04$ throughout
training instead of rising to $0.71$ as in \autoref{fig:failure}b, i.e., the noisy input no longer gives the token away.

\textbf{Comparison with a learned noise schedule.}
LangFlow \citep{langflow} learns the schedule by drawing levels
from a Gumbel distribution over the log noise-to-signal ratio
and fitting its parameters online to
the per-token cross-entropy so that the density follows the information gained at
each level. 
We implemented this approach in our model and compared it with our fixed
schedule at $c = \sqrt{d_e}$. 
As illustrated in \autoref{fig:ablations}b, the learned schedule
scores below the fixed one at the same radius, and both fall well short of
$c = 1.2$, the best scale in our ablation study of \autoref{fig:ablations}a.
To keep the ablation cost manageable, we did not run a full grid search over
 $(c, \mu)$ independently of $t^\star$. 
 Instead, we matched the body's log-SNR across scales and sampled on each run's 
 training-time quantiles.

\textbf{Self-flow.}
\label{sec:exp-sc}
We also adopt Self-Flow \citep{self_flow} with its default hyperparameters: each position takes a
second noise level with probability $0.25$ (the \emph{dual timestep}), and a cosine loss with weight $0.8$ aligns
the student's features after $30\%$ of the blocks with those of an EMA teacher after $70\%$ of the blocks, with the
teacher only seeing the input at the cleaner level.
As shown in \autoref{fig:ablations}c, the dual
timestep lowers gen-PPL without improving MAUVE.
Adding the teacher loss improved MAUVE while lowering gen-PPL further, so we decided to keep it for pre-training.

\subsection{Semi-AR Training with a Variable First Block}
\label{sec:semiar}
To use FLUNG as a language model, with prompts, answers of arbitrary length
and a natural stopping behavior, we adopt semi-autoregressive generation as in block
diffusion \citep{block_diffusion} where sequences are generated in blocks of $C$
tokens.
As in block diffusion, we train on a clean and a noisy copy of each document with block-causal
attention, draw one noise level per block and supervise only the noisy copy.
We add one twist to align training with sampling. Specifically, the first
block holds $r \sim \mathcal{U}\{1, \dots, C\}$ tokens, so that a prompt of any
length ends on a block boundary seen in training.

\subsection{Matched Comparison at 1B Scale}
\label{sec:matched-cmp}
\ifbflicml\begin{wraptable}{r}{0.45\textwidth}
\vspace{-1.2em}
\begin{bflsurface}
\centering
\caption{\textbf{Pre-trained} models on generative benchmarks. Superscripts give the number of shots. 
}
\label{tab:results-base-8b}
\ifbflicml\scriptsize\renewcommand{\arraystretch}{0.95}\setlength{\tabcolsep}{3.5pt}\else\small\setlength{\tabcolsep}{4pt}\fi
\begin{adjustbox}{max width=\linewidth}%
\begin{tabular}{l O cc}
\bflheadrow \bflth{Model} & \multicolumn{1}{c}{\bflth{FLUNG}} & \bflth{LLaDA-8B} & \bflth{Dream-7B} \\
Tokens     & 1T & 2.3T & 18.6T \\
\midrule
GSM8K      & \underline{74.2}\sh{4} & 70.3\sh{4} & \textbf{77.2}\sh{8} \\
\bflzebra MATH       & \textbf{39.7}\sh{4} & 31.4\sh{4} & \underline{39.6}\sh{4} \\
HumanEval  & \underline{41.5}\sh{0} & 35.4\sh{0} & \textbf{57.9}\sh{0} \\
\bflzebra MBPP       & 35.6\sh{4} & \underline{40.0}\sh{4} & \textbf{56.2}\sh{4} \\
\bottomrule
\end{tabular}%
\end{adjustbox}
\end{bflsurface}
\vspace{-1em}
\end{wraptable}
\fi
To fairly compare flow matching with discrete diffusion, we considered four different models at 1B scale.
Specifically, we trained an autoregressive Llama-3-style model (AR), a masked diffusion model (MDM) with LLaDA's objective, 
the same model with uniform-noise corruption (UDM), and the VFM trained with our recipe of \autoref{sec:recipe}.
All four share a transformer with $24$ blocks of width $1{,}536$ and $24$ heads and are pre-trained on
$100$B tokens, mid-trained on $20$B tokens and fine-tuned on the same data. The diffusion models use block size $32$
during pre- and mid-training and $128$ during SFT.
We sample the discrete variants with confidence-threshold decoding \citep{wu2025fastdllm} at $\tau = 0.9$ 
and VFM according to \autoref{tab:sampling}.

\begin{figure}[t]
\centering
\includegraphics[width=\ifbflicml 0.85\else 0.9\fi\textwidth]{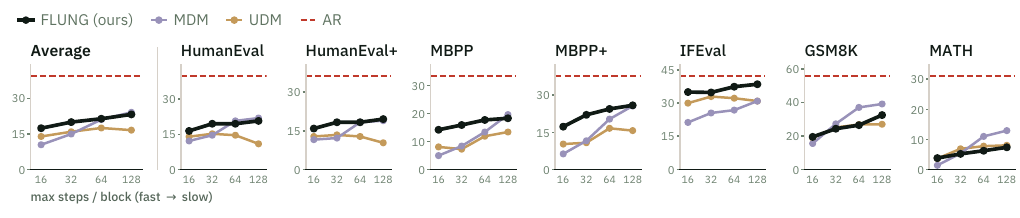}
\caption{\textbf{Parallel decoding with matched training} shows that FLUNG is more robust to parallel decoding than discrete diffusion models 
and tends to better hold its generative quality at lower step budgets.
}
\label{fig:cmp1b-compute}
\end{figure}

As shown in \autoref{fig:cmp1b-compute}, the autoregressive model is clearly ahead of every diffusion model on all
seven tasks. With one token per step, the VFM and MDM are on par on average ($23.3$ and $24.1$).
However, the picture changes under aggressive parallel decoding, the main motivation for diffusion language models. 
As the step budget shrinks, FLUNG loses far less quality than MDM while remaining well ahead of UDM.
Specifically, at four tokens per step it leads on five of the seven tasks, and at eight tokens per step on
all seven.

\section{Scaling Up}
\label{sec:scaling}
\newcommand{\tbd}{\textcolor{bflsage}{\textbf{?}}}
\newcommand{\byus}{\rlap{\raisebox{0.55ex}{\includegraphics[height=0.62em]{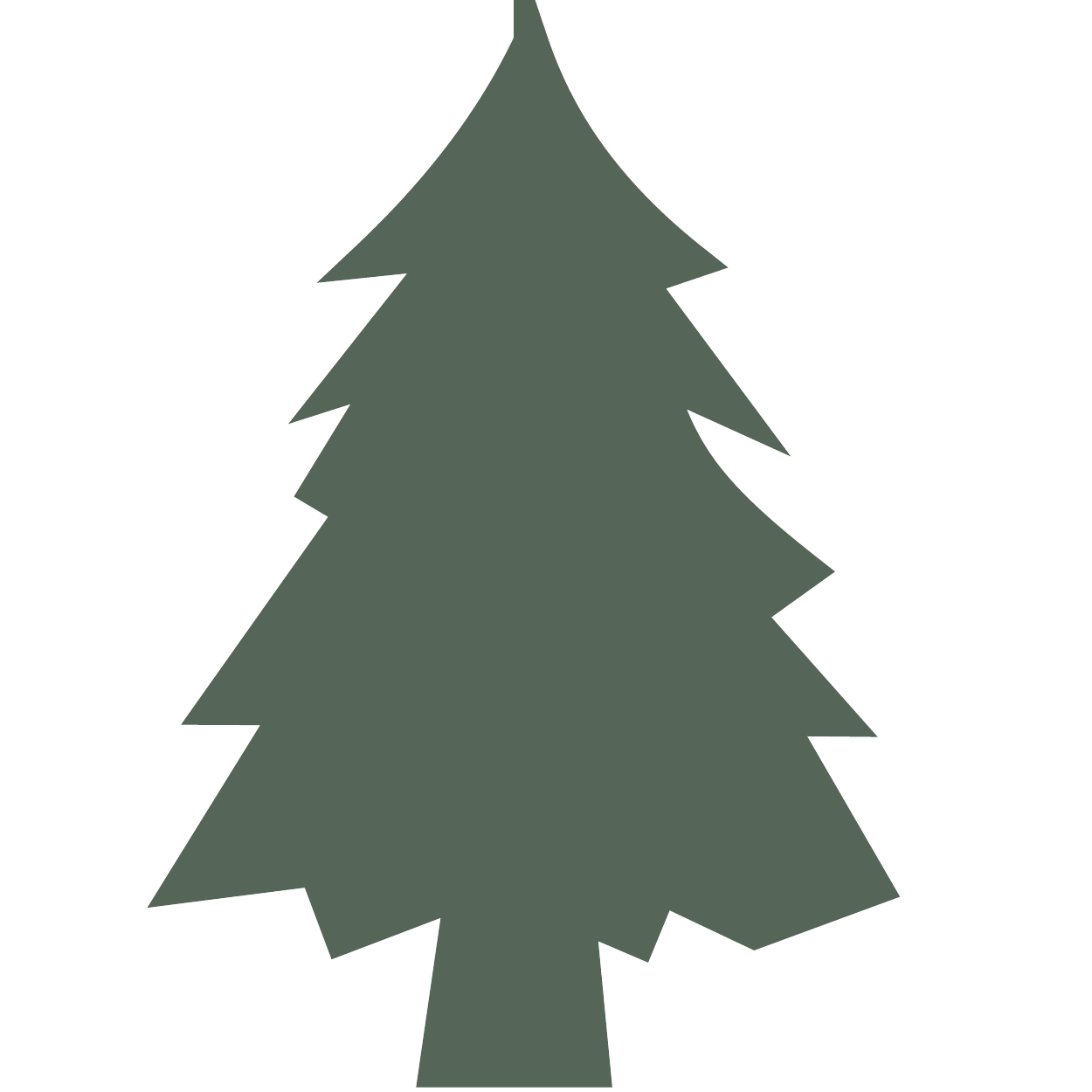}}}}
\newcommand{\byusinline}{\raisebox{-0.1ex}{\includegraphics[height=0.8em]{figures/bfl-tree.pdf}}}

\subsection{Pre-Training and Mid-Training}
\label{sec:pretrain}
We scale FLUNG to $8$B parameters and train 
with blocks of $C = 32$ tokens for $500$k steps on about $0.82$T tokens, 
with sequences of up to $2048$ tokens. 
We then increase the sequence length to $5120$ tokens and continue training for $200$B tokens on a mid-training mix built mostly from 
the Dolmino collection \citep{dolma3_dolmino} with a small replay of the pre-training data.
We refer to \autoref{app:training} for the data mixtures and all training settings.

\ifbflicml\else\begin{wraptable}{r}{0.45\textwidth}
\vspace{-1.2em}
\begin{bflsurface}
\centering
\caption{\textbf{Pre-trained} models on generative benchmarks. Superscripts give the number of shots. 
}
\label{tab:results-base-8b}
\ifbflicml\scriptsize\renewcommand{\arraystretch}{0.95}\setlength{\tabcolsep}{3.5pt}\else\small\setlength{\tabcolsep}{4pt}\fi
\begin{adjustbox}{max width=\linewidth}%
\begin{tabular}{l O cc}
\bflheadrow \bflth{Model} & \multicolumn{1}{c}{\bflth{FLUNG}} & \bflth{LLaDA-8B} & \bflth{Dream-7B} \\
Tokens     & 1T & 2.3T & 18.6T \\
\midrule
GSM8K      & \underline{74.2}\sh{4} & 70.3\sh{4} & \textbf{77.2}\sh{8} \\
\bflzebra MATH       & \textbf{39.7}\sh{4} & 31.4\sh{4} & \underline{39.6}\sh{4} \\
HumanEval  & \underline{41.5}\sh{0} & 35.4\sh{0} & \textbf{57.9}\sh{0} \\
\bflzebra MBPP       & 35.6\sh{4} & \underline{40.0}\sh{4} & \textbf{56.2}\sh{4} \\
\bottomrule
\end{tabular}%
\end{adjustbox}
\end{bflsurface}
\vspace{-1em}
\end{wraptable}
\fi
\textbf{Evaluation.}
We primarily evaluate FLUNG on generative tasks and sample it according to \autoref{tab:sampling}.
As shown in \autoref{tab:results-base-8b}, FLUNG outperforms LLaDA on GSM8K and MATH and matches
Dream on MATH, although Dream is initialized from Qwen2.5 pre-trained on $18$T tokens \citep{dream}. 
On code, FLUNG leads LLaDA on HumanEval but trails it on MBPP. 
Additional evaluations on multiple-choice tasks can be found in \autoref{app:eval}.

\subsection{Supervised Fine-Tuning}
\label{sec:sft}

We fine-tune FLUNG starting from the mid-trained checkpoint on chat-formatted data
covering code, math, general instruction following and science on $4.7$B tokens.
From here on, we use a bigger block size of $C = 128$ tokens.
Similarly to pre-training, we follow the semi-AR paradigm and only duplicate 
the completion while keeping a variable first block.
We refer to \autoref{app:training} for more details about our data mix and hyperparameter choices.

\ifbflicml\begin{figure}[t]
\centering
\includegraphics[width=\linewidth]{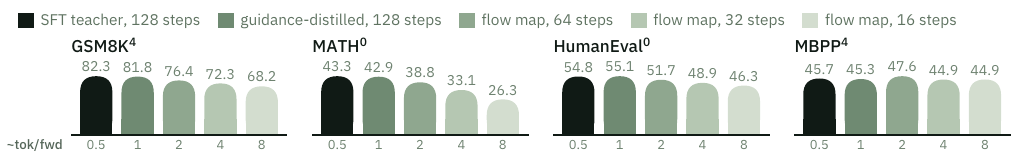}
\caption{Distillation of the SFT model. Bars are means over three sampling seeds and
tok/fwd denotes the number of generated tokens per forward pass. Superscripts give the number of
shots.}
\label{fig:distill-stages}
\end{figure}
\fi
\subsection{Distillation}
\label{sec:distill}
\textbf{Guidance distillation.}
The SFT teacher needs $256$ forward passes per $128$-token block since it 
uses self-conditioning guidance during sampling.
Therefore, we teach a student to reproduce its teacher's self-conditioned prediction 
in a single forward pass in order to halve the cost per step. 
By default, the teacher uses 128 denoising steps per block with guidance scale $\omega = 1.5$.
As seen in \autoref{fig:distill-stages}, the guidance-distilled model matches its teacher within
seed noise on all four math and code benchmarks.

\textbf{Flow-map distillation.}
Subsequently, we follow flow-map distillation \citep{cat_flow_maps, discrete_flow_maps} and train a
second student initialized from the guidance-distilled model to jump directly between distant nodes 
of the teacher's $128$-step trajectory. 
Specifically, we cache the teacher's sampling trajectory and train the student with 
a KL divergence to the teacher's prediction.
For grid nodes $t_i > t_j$ of the cached trajectory $(x_{t_k})_k$, the student $f_\theta(\cdot\,; t_i \to t_j)$ is
additionally conditioned on the target time and jumps from $x_{t_i}$ to $t_j$.
Therefore, we minimize
\begin{equation}
  \mathcal{L}_{\mathrm{FM}} = \mathbb{E}_{i<j}\Big[\sum_{l} \mathrm{KL}\big(\bar p^{\,l}_{j-1} \,\big\|\, p^l_{\theta, i \to j}\big)\Big],
  \label{eq:flowmap}
\end{equation}
where $p^l_{\theta, i \to j} = p_\theta^l(\cdot \mid x_{t_i}; t_i \to t_j)$ is the student's jump and
$\bar p^{\,l}_{j-1} = p_{\bar\theta}^l(\cdot \mid x_{t_{j-1}}, t_{j-1})$ the teacher's prediction at its last step into $t_j$.
As seen in \autoref{fig:distill-stages}, the distilled model keeps most of the full model's quality 
at $64$ steps and trades more quality for speed with fewer steps.

\ifbflicml\else\begin{figure}[t]
\centering
\includegraphics[width=\linewidth]{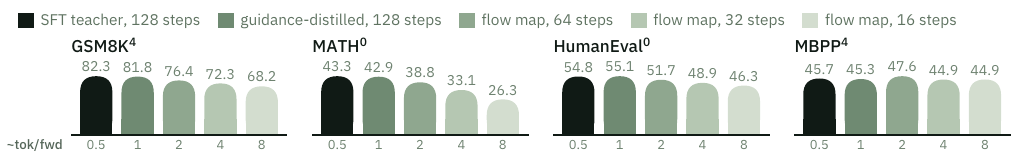}
\caption{Distillation of the SFT model. Bars are means over three sampling seeds and
tok/fwd denotes the number of generated tokens per forward pass. Superscripts give the number of
shots.}
\label{fig:distill-stages}
\end{figure}
\fi

\subsection{Reinforcement Learning}
\label{sec:rl}
\label{sec:dpo}

We split the RL post-training of our distilled model into two stages. 
The first trains with DPO on preference pairs 
and secures the easy gains. 
The second applies GRPO-style online policy optimization across a 
mix of environments and further improves performance on the difficult cases.

\ifbflicml\else\begin{figure}[t]
\centering
\includegraphics[width=\linewidth]{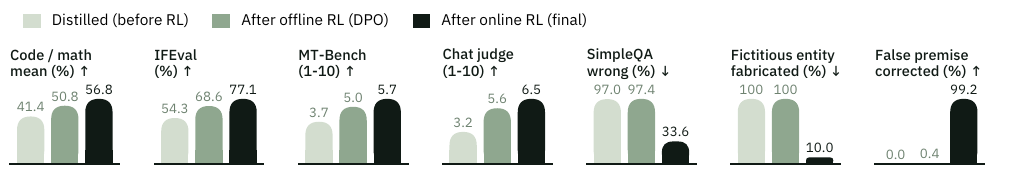}
\caption{\textbf{Effect of the RL stages} on the performance of FLUNG~8B.
The code/math mean averages seven benchmarks over four sampling seeds.
All scores come from our internal few-shot evaluation at $32$ steps per block and can differ from \autoref{tab:results-instruct}.
}
\label{fig:rl-gains}
\end{figure}
\fi

\ifbflicml\else\bflkeeprownext
\begin{table}[t]
\centering
\caption{\textbf{Post-trained} models on zero-shot open-ended generative benchmarks.
Early stopping (ES) stops denoising a block once its readout argmax
has not changed for $n=4$ consecutive steps.
FLUNG scores are means over three sampling seeds.
$^{\dagger}$MATH-500. \byusinline denotes our own evaluation; MT-Bench uses GPT-4.1.
}
\label{tab:results-instruct}
\small
\ifbflicml\setlength{\tabcolsep}{2.7pt}\renewcommand{\arraystretch}{1.09}\else\setlength{\tabcolsep}{3.6pt}\fi
\def\bflovl{\dimexpr\tabcolsep+0.4pt\relax}
\definecolor{bflesy}{HTML}{1A7F64}
\definecolor{bflar}{HTML}{7A7D82}
\newcommand{\ar}[1]{\textcolor{bflar}{#1}}
\newcommand{\es}[2]{#1{\scriptsize/\textcolor{bflesy}{#2}}}
\newcommand{\ptag}[1]{{\scriptsize #1}}
\begin{adjustbox}{max width=\textwidth}
\begin{tabular}{c l c c c cc cccc cc}
\ifbflicml\toprule\fi
\multicolumn{1}{>{\columncolor{bflhdrbase}[\bflovl][\bflovl]}c}{} & \multicolumn{1}{>{\columncolor{bflhdrbase}[\bflovl][\bflovl]}l}{} & \multicolumn{1}{>{\columncolor{bflhdrbase}[\bflovl][\bflovl]}c}{} & \multicolumn{1}{>{\columncolor{bflhdrbase}[\bflovl][\bflovl]}c}{} & \multicolumn{1}{>{\columncolor{bflhdrbase}[\bflovl][\bflovl]}c}{} & \multicolumn{2}{>{\columncolor{bflhdrmath}[\bflovl][\bflovl]}c}{\bflthlight{Mathematics}} & \multicolumn{4}{>{\columncolor{bflhdrcode}[\bflovl][\bflovl]}c}{\bflthlight{Code}} & \multicolumn{2}{>{\columncolor{bflhdralign}[\bflovl][\bflovl]}c}{\bflthlight{Alignment}} \\
\multicolumn{1}{>{\columncolor{bflhdrbase}[\bflovl][\bflovl]}c}{} & \multicolumn{1}{>{\columncolor{bflhdrbase}[\bflovl][\bflovl]}l}{\multirow{-2}{*}{\bflth{Model}}} & \multicolumn{1}{>{\columncolor{bflhdrbase}[\bflovl][\bflovl]}c}{\multirow{-2}{*}{\bflth{Tok.}}} & \multicolumn{1}{>{\columncolor{bflhdrbase}[\bflovl][\bflovl]}c}{\multirow{-2}{*}{\bflth{Post.}}} & \multicolumn{1}{>{\columncolor{bflhdrbase}[\bflovl][\bflovl]}c}{\multirow{-2}{*}{\bflth{tok/fwd}}} & \multicolumn{1}{>{\columncolor{bflhdrmathsub}[\bflovl][\bflovl]}c}{\bflth{GSM8K}} & \multicolumn{1}{>{\columncolor{bflhdrmathsub}[\bflovl][\bflovl]}c}{\bflth{MATH}} & \multicolumn{1}{>{\columncolor{bflhdrcodesub}[\bflovl][\bflovl]}c}{\bflth{HE}} & \multicolumn{1}{>{\columncolor{bflhdrcodesub}[\bflovl][\bflovl]}c}{\bflth{HE+}} & \multicolumn{1}{>{\columncolor{bflhdrcodesub}[\bflovl][\bflovl]}c}{\bflth{MBPP}} & \multicolumn{1}{>{\columncolor{bflhdrcodesub}[\bflovl][\bflovl]}c}{\bflth{MBPP+}} & \multicolumn{1}{>{\columncolor{bflhdralignsub}[\bflovl][\bflovl]}c}{\bflth{IFEval}} & \multicolumn{1}{>{\columncolor{bflhdralignsub}[\bflovl][\bflovl]}c}{\bflth{MT-Bench}} \\
 & \ar{LLaMA3 8B~{\hypersetup{citecolor=bflar}\citep{llama}}} & \ar{15T} & \ar{\ptag{SFT+RL}} & \ar{1}
  & \ar{67.5\byus} & \ar{29.6} & \ar{57.9\byus} & \ar{54.9\byus} & \ar{55.0\byus} & \ar{60.8\byus} & \ar{49.7} & \ar{7.02\byus} \\
\bflzebra \cellcolor{white}\multirow{-2}{*}{\rotatebox[origin=c]{90}{\scriptsize\textit{\ar{AR}}}} & \ar{OLMo 3 7B~{\hypersetup{citecolor=bflar}\citep{olmo3}}} & \ar{6.1T} & \ar{\ptag{SFT+RL}} & \ar{1}
  & \ar{92.6\byus} & \ar{87.3} & \ar{83.5\byus} & \ar{80.5\byus} & \ar{68.6\byus} & \ar{60.2} & \ar{85.6} & \ar{8.14\byus} \\
\midrule
 & LLaDA 8B~\citep{llada} & 2.3T & \ptag{SFT} & 1
  & 79.1\byus & 31.9 & 40.9\byus & 36.0\byus & 41.0\byus & 50.5\byus & 62.2 & 5.81\byus \\
\bflzebra \cellcolor{white} & LLaDA 1.5 8B~\citep{llada15} & 2.3T & \ptag{SFT+RL} & 1
  & 79.9\byus & 42.6 & 41.5\byus & 37.8\byus & 40.8\byus & 49.5\byus & \underline{66.2} & \underline{6.01}\byus \\
 & iLLaDA 8B-thinking~\citep{illada} & 12T & \ptag{SFT} & 1
  & 89.0 & \underline{56.7} & 65.9 & 54.3\byus & 58.0 & 41.0\byus & 55.3\byus & \textbf{6.69}\byus \\
\bflzebra \cellcolor{white} & Dream 7B~\citep{dream} & 18.6T & \ptag{SFT} & 1
  & 81.0 & 39.2 & 58.5\byus & 53.0\byus & 57.2\byus & 60.3\byus & 62.5 & 5.84\byus \\
 & d1-LLaDA 8B~\citep{d1} & 2.3T & \ptag{SFT+RL} & 2
  & 82.1 & 40.2\rlap{\textsuperscript{\scriptsize$\dagger$}} & 37.8 & -- & 44.7 & -- & -- & -- \\
\bflzebra \cellcolor{white} & STP 8B~\citep{stp} & 2.3T & \ptag{SFT+RL} & 2
  & 81.0 & 36.2\rlap{\textsuperscript{\scriptsize$\dagger$}} & -- & -- & -- & -- & -- & -- \\
\multirow{-7}{*}{\rotatebox[origin=c]{90}{\scriptsize\textit{Discrete diffusion}}} & ReFusion 7B~\citep{refusion} & 18T & \ptag{SFT} & --
  & 80.2 & 46.4 & 68.9 & -- & \textbf{61.6} & -- & -- & -- \\
\midrule
 & Sigma 8B ($8$\,/\,$4$ steps)~\citep{sigma} & ${\gg}2.3$T & \ptag{SFT} & \es{2}{3.6}
  & \es{\textbf{89.2}}{68.1}\byus & \es{\textbf{68.8}}{32.3}\byus & \es{\textbf{75.0}}{63.4}\byus & \es{\textbf{72.4}}{61.0}\byus & \es{\underline{58.9}}{49.9}\byus & \es{\textbf{63.3}}{56.3}\byus & \es{45.2}{33.1}\byus & \es{4.69}{2.30}\byus \\
\rowcolor{bflours} \cellcolor{white} & FLUNG 8B ($64$ steps){\scriptsize\,/\,+ES} & 1T & \ptag{SFT+RL} & \es{2}{4.8}
  & \es{88.9}{87.9} & \es{51.0}{\textbf{50.5}} & \es{\underline{71.7}}{\textbf{70.7}} & \es{\underline{67.1}}{\textbf{65.7}} & \es{57.7}{\textbf{56.5}} & \es{\underline{62.7}}{60.8} & \es{\textbf{76.3}}{\textbf{76.0}} & \es{5.78}{5.68} \\
\rowcolor{bflours} \cellcolor{white}\multirow{-3}{*}{\rotatebox[origin=c]{90}{\scriptsize\textit{Flow}}} & FLUNG 8B ($32$ steps){\scriptsize\,/\,+ES} & 1T & \ptag{SFT+RL} & \es{4}{6.5}
  & \es{\underline{89.1}}{\textbf{88.5}} & \es{50.3}{49.7} & \es{70.5}{70.3} & \es{65.9}{\textbf{65.7}} & \es{56.8}{56.1} & \es{62.5}{\textbf{61.9}} & \es{76.1}{75.6} & \es{5.64}{\textbf{5.71}} \\
\bottomrule
\end{tabular}
\end{adjustbox}
\end{table}
\fi

\textbf{Stage 1 (DPO).} For each prompt, we mine a chosen answer $y_w$ and a rejected answer
$y_l$ from the model's own samples, scored by unit tests, a reference answer or an LLM judge.
Then, we train offline similarly to Diffusion-DPO \citep{diffusion_dpo}, which 
replaces the log-likelihood ratio between policy and reference with a difference
of their training losses.
Contrary to Diffusion-DPO, 
our model is trained with the cross-entropy of \autoref{eq:prelim-ce} rather than a denoising regression.
Specifically, we replace the squared error of Diffusion-DPO by the energy of \autoref{eq:energy}, 
and add an anchor on the chosen answer, resulting in the following loss:
\begin{equation}
\mathcal{L}_{\mathrm{DPO}} = -\log\sigma\big(\beta\,[\delta_\theta(y_w) - \delta_\theta(y_l)]\big) + \lambda\,E_\theta(y_w),
\label{eq:dpo}
\end{equation}
where $\delta_\theta(y) = E_{\mathrm{ref}}(y) - E_\theta(y)$ is the energy margin over the reference, $\beta$ scales the preference margin, and the second term with weight $\lambda$ anchors the
cross-entropy of the chosen answer. 
We found the anchor loss necessary in order to stabilize DPO and
avoid the likelihood displacement failure \citep{likelihood_displacement}.
As shown in \autoref{fig:rl-gains}, offline RL raises the mean of seven code and math benchmarks from 41.4 to 50.8
while improving the instruction following and chat capabilities of our model.
We refer to Appendix~\ref{app:post} for more details about our loss derivation and overall setup.

\ifbflicml\begin{figure}[t]
\centering
\includegraphics[width=\linewidth]{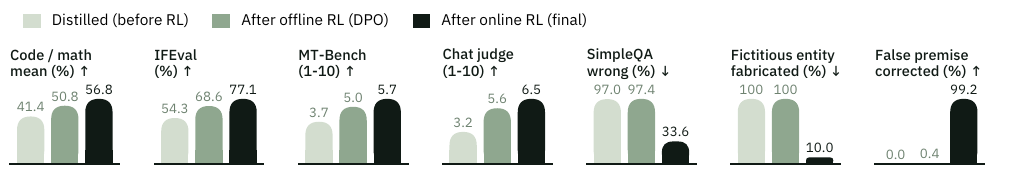}
\caption{\textbf{Effect of the RL stages} on the performance of FLUNG~8B.
The code/math mean averages seven benchmarks over four sampling seeds.
All scores come from our internal few-shot evaluation at $32$ steps per block and can differ from \autoref{tab:results-instruct}.
}
\label{fig:rl-gains}
\end{figure}
\fi
\ifbflicml\fi
\textbf{Stage 2 (GRPO).}
Although DPO improves performance substantially, it suffers from the known limitations of offline RL.
As the policy drifts away from the reference during training, the collected pairs no longer
reflect the answers the policy generates.
Reaching the best performance with DPO alone
would require expensive rounds of resampling the pairs and rerunning DPO. 
Instead, we add a second, online stage that samples new rollouts from the policy after each gradient step. 
In our experiments, this online stage improves performance substantially beyond the offline stage 
as shown in \autoref{fig:rl-gains}.

Specifically, at each step, we sample a group of rollouts per prompt and score each with a reward from unit
tests, reference answers, constraint checkers, or an LLM judge.
Since a flow model has no tractable log-likelihood, we use the negative energy of
\autoref{eq:energy} as its proxy, i.e., $\log\pi_\theta(y) \approx -E_\theta(y)$.
This results in the following loss:
\begin{equation}
  \mathcal{L}_{\mathrm{GRPO}} = \frac{1}{N}\sum_{i} \Big[A_i\,E_\theta(y_i) + \eta\, k\big(-\delta_\theta(y_i)\big)\Big],
  \label{eq:rl}
\end{equation}
where $A_i$ is the advantage of the $i$-th rollout, $N$ is the number of rollouts, and the second term
with weight $\eta$ and $k(d) = e^{d} - d - 1$ penalizes the energy drift from the reference.
In fact, this can be thought of as the one-step estimate of d1~\citep{d1} adapted to a flow model. 
In our preliminary experiments, this was more stable and easier to tune than Flow-GRPO~\citep{flow_grpo},
which uses the per-step likelihood of an equivalent SDE sampler.
We refer the reader to Appendix~\ref{app:rl} for the derivation of our loss, environment details, and filtering pipeline.

\subsection{Results}
\label{sec:post-results}
As seen in \autoref{fig:rl-gains},
online RL further improves on every metric.
It raises the code and math mean from 50.8 to 56.8 and IFEval from 68.6 to 77.1 while improving both
chat scores.
The largest gain is in factuality, where the model learns calibrated abstention rather than guessing.
This cuts wrong SimpleQA answers from 97\% to 34\% and fabrications about fictitious entities from 100\% to 10\%, while
correcting nearly all false premises. 
On PopQA, the same abstention training cuts wrong answers from 85.1\% to 18.1\% while preserving most correct answers.

As seen in \autoref{tab:results-instruct}, among open-source discrete
diffusion models, FLUNG~8B matches or exceeds prior baselines across
math, code, and instruction following.
In particular, compared to iLLaDA~8B~\citep{illada}, our model trails on MATH but matches or
leads on GSM8K and coding benchmarks.
On the open-ended chat benchmark MT-Bench under the same judge, FLUNG~8B performs on par with LLaDA and
Dream and lags behind LLaDA~1.5 and iLLaDA~8B.
Notably, most baselines generate one
token per forward pass, whereas FLUNG~8B generates about two at $64$ steps per block
and about four at $32$ steps while preserving most of the quality.
Stopping a block early once its readout has stabilized raises this to $4.8$ and $6.5$ tokens per forward pass.
Compared to the concurrent Sigma~8B~\citep{sigma}, our model tolerates more aggressive parallel decoding.
Sigma's performance degrades sharply from two to $3.6$ tokens per forward pass.
At two tokens per forward pass, Sigma outperforms FLUNG~8B on math and code, largely because it is warm-started
from a strong autoregressive model and keeps an auxiliary autoregressive loss.
In contrast, FLUNG~8B is pre-trained without autoregressive initialization or an auxiliary autoregressive loss.
Finally, compared to autoregressive baselines trained on much larger budgets
such as OLMo~3~7B~\citep{olmo3}, our model still trails behind on most
benchmarks by a clear gap.

\section{Conclusion}
\label{sec:conclusion}
In this work, we propose a reproducible training recipe for language flow models, guided by an analysis of the decodability boundary, proper architectural design, and adequate 
noise schedules targeting the discrete nature of language. 
Furthermore, we share successful distillation and post-training recipes to unlock the full potential of language flow models.
With this recipe, we train FLUNG, an $8$B-parameter language flow model, from scratch on $1$T open-source tokens. It
matches open-source discrete diffusion baselines while remaining robust under parallel decoding.
We hope this work will lead to more adoption of flow models and inspire
further research in this direction.

\section{Limitations}
\label{sec:limitations}
First, semi-autoregressive training packs every document twice, as a clean copy that serves as context and
a noisy copy that is supervised. This doubles the number of tokens processed per supervised token and thus
roughly doubles the training compute relative to autoregressive training on the same data.

Second, the variable first block aligns the block grid of training with that at inference, but sampling
still denoises blocks of a fixed size. Letting the model choose the block size from the context could make
generation more flexible and efficient. We leave this to future work.

Third, our $8$B model is trained from scratch on only $1$T tokens, which is substantially less 
than modern autoregressive models and AR-initialized diffusion models.
Scaling the pre-training budget further to determine how closely language flow models 
can match frontier open-source autoregressive models at comparable compute 
remains an important direction for future work.

Finally, our embedding-scale ablation in \autoref{sec:exp-scale} does not 
isolate an intrinsic effect of the radius $c$ from all time and SNR parameterization choices. 
While we shift the logit-normal body to match its log-SNR across scales and sample on each run's 
training-time quantiles, the two uniform tails ($t_{\mathrm{lo}}, t_{\mathrm{hi}}$) 
remain fixed in $t$.
That said, the tailless learned schedule at $c = \sqrt{d_e}$ also trails our small-radius variants.
Determining whether an independent $(c, \mu)$ schedule 
search recovers the same quality at $c = \sqrt{d_e}$ is left for future work.

\bibliography{references}

\begin{thebibliography}{78}
\providecommand{\natexlab}[1]{#1}
\providecommand{\url}[1]{\texttt{#1}}
\expandafter\ifx\csname urlstyle\endcsname\relax
  \providecommand{\doi}[1]{doi: #1}\else
  \providecommand{\doi}{doi: \begingroup \urlstyle{rm}\Url}\fi

\bibitem[Ahmad et~al.(2025{\natexlab{a}})Ahmad, Ficek, Samadi, Huang, Noroozi,
  Majumdar, and Ginsburg]{opencodeinstruct}
Ahmad, W.~U., Ficek, A., Samadi, M., Huang, J., Noroozi, V., Majumdar, S., and
  Ginsburg, B.
\newblock {OpenCodeInstruct}: A large-scale instruction tuning dataset for code
  {LLMs}.
\newblock \emph{arXiv preprint arXiv:2504.04030}, 2025{\natexlab{a}}.

\bibitem[Ahmad et~al.(2025{\natexlab{b}})Ahmad, Narenthiran, Majumdar, Ficek,
  Jain, Huang, Noroozi, and Ginsburg]{opencodereasoning}
Ahmad, W.~U., Narenthiran, S., Majumdar, S., Ficek, A., Jain, S., Huang, J.,
  Noroozi, V., and Ginsburg, B.
\newblock {OpenCodeReasoning}: Advancing data distillation for competitive
  coding.
\newblock In \emph{COLM}, 2025{\natexlab{b}}.

\bibitem[{Allen Institute for AI}(2025)]{dolma3_dolmino}
{Allen Institute for AI}.
\newblock {Dolma 3 Dolmino} mix (100b).
\newblock
  \url{https://huggingface.co/datasets/allenai/dolma3_dolmino_mix-100B-1125},
  2025.

\bibitem[Arriola et~al.(2025)Arriola, Gokaslan, Chiu, Yang, Qi, Han, Sahoo, and
  Kuleshov]{block_diffusion}
Arriola, M., Gokaslan, A., Chiu, J.~T., Yang, Z., Qi, Z., Han, J., Sahoo,
  S.~S., and Kuleshov, V.
\newblock Block diffusion: Interpolating between autoregressive and diffusion
  language models.
\newblock In \emph{ICLR}, 2025.

\bibitem[Austin et~al.(2021)Austin, Johnson, Ho, Tarlow, and van~den
  Berg]{d3pm}
Austin, J., Johnson, D.~D., Ho, J., Tarlow, D., and van~den Berg, R.
\newblock Structured denoising diffusion models in discrete state-spaces.
\newblock In \emph{NeurIPS}, 2021.

\bibitem[Batzolis et~al.(2026)Batzolis, Girolami, and Ambrogioni]{cobit}
Batzolis, G., Girolami, M., and Ambrogioni, L.
\newblock {CoBit}: Language modeling with bitstream diffusion.
\newblock \emph{arXiv preprint arXiv:2605.07013}, 2026.

\bibitem[Ben~Allal et~al.(2025)Ben~Allal, Lozhkov, Bakouch,
  Mart{\'i}n~Bl{\'a}zquez, Penedo, Tunstall, Marafioti,
  Piqueres~Laj{\'a}r{\'i}n, Kydl{\'\i}{\v{c}}ek, Srivastav, Lochner, Fahlgren,
  Nguyen, Burtenshaw, Fourrier, Zhao, Larcher, Morlon, Zakka, Raffel,
  Von~Werra, and Wolf]{smollm2}
Ben~Allal, L., Lozhkov, A., Bakouch, E., Mart{\'i}n~Bl{\'a}zquez, G., Penedo,
  G., Tunstall, L., Marafioti, A., Piqueres~Laj{\'a}r{\'i}n, A.,
  Kydl{\'\i}{\v{c}}ek, H., Srivastav, V., Lochner, J., Fahlgren, C., Nguyen,
  X.-S., Burtenshaw, B., Fourrier, C., Zhao, H., Larcher, H., Morlon, M.,
  Zakka, C., Raffel, C., Von~Werra, L., and Wolf, T.
\newblock {SmolLM2}: When smol goes big --- data-centric training of a fully
  open small language model.
\newblock In \emph{COLM}, 2025.

\bibitem[Blattmann et~al.(2023{\natexlab{a}})Blattmann, Dockhorn, Kulal,
  et~al.]{svd}
Blattmann, A., Dockhorn, T., Kulal, S., et~al.
\newblock Stable video diffusion: Scaling latent video diffusion models to
  large datasets.
\newblock \emph{arXiv preprint arXiv:2311.15127}, 2023{\natexlab{a}}.

\bibitem[Blattmann et~al.(2023{\natexlab{b}})Blattmann, Rombach, Ling,
  Dockhorn, Kim, Fidler, and Kreis]{video_diffusion}
Blattmann, A., Rombach, R., Ling, H., Dockhorn, T., Kim, S.~W., Fidler, S., and
  Kreis, K.
\newblock Align your latents: High-resolution video synthesis with latent
  diffusion models.
\newblock In \emph{CVPR}, 2023{\natexlab{b}}.

\bibitem[Chefer et~al.(2026)Chefer, Esser, Lorenz, Podell, Raja, Tong,
  Torralba, and Rombach]{self_flow}
Chefer, H., Esser, P., Lorenz, D., Podell, D., Raja, V., Tong, V., Torralba,
  A., and Rombach, R.
\newblock {Self-Supervised Flow Matching for Scalable Multi-Modal Synthesis}.
\newblock In \emph{ICML}, 2026.

\bibitem[Chemseddine et~al.(2026)Chemseddine, Kornhardt, and
  Steidl]{spherical_flows}
Chemseddine, J., Kornhardt, G., and Steidl, G.
\newblock Spherical flows for sampling categorical data.
\newblock In \emph{NeurIPS}, 2026.

\bibitem[Chen et~al.(2023)Chen, Zhang, and Hinton]{self_conditioning}
Chen, T., Zhang, R., and Hinton, G.
\newblock Analog bits: Generating discrete data using diffusion models with
  self-conditioning.
\newblock In \emph{ICLR}, 2023.

\bibitem[Chen et~al.(2026)Chen, Liang, Sui, Guo, Cheng, You, and Liu]{langflow}
Chen, Y., Liang, C., Sui, H., Guo, R., Cheng, C., You, J., and Liu, G.
\newblock {LangFlow}: Continuous diffusion rivals discrete in language
  modeling.
\newblock In \emph{NeurIPS}, 2026.

\bibitem[Davis et~al.(2026)Davis, Filippova, Ablin, Turrisi, Shidani, Cuturi,
  and B{\'e}thune]{scaling_cfm}
Davis, O., Filippova, A., Ablin, P., Turrisi, V., Shidani, A., Cuturi, M., and
  B{\'e}thune, L.
\newblock Scaling categorical flow maps.
\newblock \emph{arXiv preprint arXiv:2605.07820}, 2026.

\bibitem[Deschenaux \& Gulcehre(2026)Deschenaux and Gulcehre]{sflm}
Deschenaux, J. and Gulcehre, C.
\newblock Language modeling with hyperspherical flows.
\newblock \emph{TMLR}, 2026.

\bibitem[Deschenaux et~al.(2026)Deschenaux, Galashov, Campbell, Wenliang,
  Thornton, Doucet, and De~Bortoli]{sdm}
Deschenaux, J., Galashov, A., Campbell, A., Wenliang, L.~K., Thornton, J.,
  Doucet, A., and De~Bortoli, V.
\newblock Simplex diffusion models.
\newblock \emph{arXiv preprint arXiv:2609.35553}, 2026.

\bibitem[Devlin et~al.(2019)Devlin, Chang, Lee, and Toutanova]{bert}
Devlin, J., Chang, M.-W., Lee, K., and Toutanova, K.
\newblock Bert: Pre-training of deep bidirectional transformers for language
  understanding.
\newblock In \emph{NAACL}, 2019.

\bibitem[Dieleman et~al.(2022)Dieleman, Sartran, Roshannai, Savinov, Ganin,
  Richemond, Doucet, Strudel, Dyer, Durkan, et~al.]{continuous_diffusion}
Dieleman, S., Sartran, L., Roshannai, A., Savinov, N., Ganin, Y., Richemond,
  P.~H., Doucet, A., Strudel, R., Dyer, C., Durkan, C., et~al.
\newblock Continuous diffusion for categorical data.
\newblock \emph{arXiv preprint arXiv:2211.15089}, 2022.

\bibitem[Eijkelboom et~al.(2024)Eijkelboom, Bartosh, Naesseth, Welling, and
  van~de Meent]{vfm}
Eijkelboom, F., Bartosh, G., Naesseth, C.~A., Welling, M., and van~de Meent,
  J.-W.
\newblock Variational flow matching for graph generation.
\newblock In \emph{NeurIPS}, 2024.

\bibitem[Esser et~al.(2024)Esser, Kulal, Blattmann, Entezari, M{\"u}ller,
  Saini, Levi, Lorenz, Sauer, Boesel, et~al.]{esser2024scaling}
Esser, P., Kulal, S., Blattmann, A., Entezari, R., M{\"u}ller, J., Saini, H.,
  Levi, Y., Lorenz, D., Sauer, A., Boesel, F., et~al.
\newblock Scaling rectified flow transformers for high-resolution image
  synthesis.
\newblock In \emph{ICML}, 2024.

\bibitem[Evans et~al.(2024)Evans, Carr, Taylor, Hawley, and Pons]{stable_audio}
Evans, Z., Carr, C., Taylor, J., Hawley, S.~H., and Pons, J.
\newblock Fast timing-conditioned latent audio diffusion.
\newblock In \emph{ICML}, 2024.

\bibitem[Grattafiori et~al.(2024)Grattafiori, Dubey, Jauhri, et~al.]{llama}
Grattafiori, A., Dubey, A., Jauhri, A., et~al.
\newblock The llama 3 herd of models.
\newblock \emph{arXiv preprint arXiv:2407.21783}, 2024.

\bibitem[Gulrajani \& Hashimoto(2023)Gulrajani and Hashimoto]{plaid}
Gulrajani, I. and Hashimoto, T.~B.
\newblock Likelihood-based diffusion language models.
\newblock In \emph{NeurIPS}, 2023.

\bibitem[Ho et~al.(2020)Ho, Jain, and Abbeel]{ddpm}
Ho, J., Jain, A., and Abbeel, P.
\newblock Denoising diffusion probabilistic models.
\newblock In \emph{NeurIPS}, 2020.

\bibitem[Hu et~al.(2026)Hu, Qiu, Lu, Zhao, Li, Kim, Andreas, and He]{elf}
Hu, K., Qiu, L., Lu, Y., Zhao, H., Li, T., Kim, Y., Andreas, J., and He, K.
\newblock {ELF}: Embedded language flows.
\newblock In \emph{NeurIPS}, 2026.

\bibitem[{Hugging Face}(2025)]{finepdfs}
{Hugging Face}.
\newblock {FinePDFs-Edu}.
\newblock \url{https://huggingface.co/datasets/HuggingFaceFW/finepdfs-edu},
  2025.

\bibitem[Kong et~al.(2024)Kong, Tian, Zhang, Min, Dai, Zhou, Xiong, Li, Wu,
  Zhang, et~al.]{hunyuanvideo}
Kong, W., Tian, Q., Zhang, Z., Min, R., Dai, Z., Zhou, J., Xiong, J., Li, X.,
  Wu, B., Zhang, J., et~al.
\newblock {HunyuanVideo}: A systematic framework for large video generative
  models.
\newblock \emph{arXiv preprint arXiv:2412.03603}, 2024.

\bibitem[Kong et~al.(2021)Kong, Ping, Huang, Zhao, and Catanzaro]{diffwave}
Kong, Z., Ping, W., Huang, J., Zhao, K., and Catanzaro, B.
\newblock {DiffWave}: A versatile diffusion model for audio synthesis.
\newblock In \emph{ICLR}, 2021.

\bibitem[Labs(2025)]{flux_2}
Labs, B.~F.
\newblock {FLUX.2: Frontier Visual Intelligence}.
\newblock \url{https://bfl.ai/blog/flux-2}, 2025.

\bibitem[Lambert et~al.(2025)Lambert, Morrison, Pyatkin, et~al.]{tulu3}
Lambert, N., Morrison, J., Pyatkin, V., et~al.
\newblock {T\"ulu} 3: Pushing frontiers in open language model post-training.
\newblock In \emph{COLM}, 2025.

\bibitem[Lee et~al.(2026)Lee, Yoo, Agarwal, Shah, Huang, Raghunathan, Hong,
  Boffi, and Kim]{lee2026flow}
Lee, C., Yoo, J., Agarwal, M., Shah, S., Huang, J., Raghunathan, A., Hong, S.,
  Boffi, N.~M., and Kim, J.
\newblock Flow map language models: One-step language modeling via continuous
  denoising.
\newblock In \emph{NeurIPS}, 2026.

\bibitem[Li et~al.(2026)Li, Guan, Wu, and Li]{refusion}
Li, J.-N., Guan, J., Wu, W., and Li, C.
\newblock Refusion: A diffusion large language model with parallel
  autoregressive decoding.
\newblock In \emph{ICLR}, 2026.

\bibitem[Li et~al.(2022)Li, Thickstun, Gulrajani, Liang, and
  Hashimoto]{diffusion_lm}
Li, X.~L., Thickstun, J., Gulrajani, I., Liang, P., and Hashimoto, T.~B.
\newblock Diffusion-{LM} improves controllable text generation.
\newblock In \emph{NeurIPS}, 2022.

\bibitem[Lipman et~al.(2023)Lipman, Chen, Ben-Hamu, Nickel, and
  Le]{flow_matching}
Lipman, Y., Chen, R. T.~Q., Ben-Hamu, H., Nickel, M., and Le, M.
\newblock Flow matching for generative modeling.
\newblock In \emph{ICLR}, 2023.

\bibitem[Liu et~al.(2026{\natexlab{a}})Liu, Zeng, Xiao,
  et~al.]{skywork_reward_v2}
Liu, C.~Y., Zeng, L., Xiao, Y., et~al.
\newblock {Skywork-Reward-V2}: Scaling preference data curation via human-{AI}
  synergy.
\newblock In \emph{ICLR}, 2026{\natexlab{a}}.

\bibitem[Liu et~al.(2023{\natexlab{a}})Liu, Chen, Yuan, Mei, Liu, Mandic, Wang,
  and Plumbley]{audioldm}
Liu, H., Chen, Z., Yuan, Y., Mei, X., Liu, X., Mandic, D., Wang, W., and
  Plumbley, M.~D.
\newblock {AudioLDM}: Text-to-audio generation with latent diffusion models.
\newblock In \emph{ICML}, 2023{\natexlab{a}}.

\bibitem[Liu et~al.(2025)Liu, Liu, Liang, Li, Liu, Wang, Wan, Zhang, and
  Ouyang]{flow_grpo}
Liu, J., Liu, G., Liang, J., Li, Y., Liu, J., Wang, X., Wan, P., Zhang, D., and
  Ouyang, W.
\newblock {Flow-GRPO}: Training flow matching models via online {RL}.
\newblock In \emph{NeurIPS}, 2025.

\bibitem[Liu et~al.(2026{\natexlab{b}})Liu, Wang, Zhong, Lian, and Yang]{stp}
Liu, J., Wang, X., Zhong, Y., Lian, D., and Yang, Y.
\newblock Efficient and stable reinforcement learning for diffusion language
  models.
\newblock \emph{arXiv preprint arXiv:2602.08905}, 2026{\natexlab{b}}.

\bibitem[Liu et~al.(2023{\natexlab{b}})Liu, Gong, and Liu]{rectified_flow}
Liu, X., Gong, C., and Liu, Q.
\newblock Flow straight and fast: Learning to generate and transfer data with
  rectified flow.
\newblock In \emph{ICLR}, 2023{\natexlab{b}}.

\bibitem[Lou et~al.(2024)Lou, Meng, and Ermon]{sedd}
Lou, A., Meng, C., and Ermon, S.
\newblock Discrete diffusion modeling by estimating the ratios of the data
  distribution.
\newblock In \emph{ICML}, 2024.

\bibitem[Nie et~al.(2025)Nie, Zhu, You, Zhang, Ou, Hu, Zhou, Lin, Wen, and
  Li]{llada}
Nie, S., Zhu, F., You, Z., Zhang, X., Ou, J., Hu, J., Zhou, J., Lin, Y., Wen,
  J.-R., and Li, C.
\newblock Large language diffusion models.
\newblock In \emph{NeurIPS}, 2025.

\bibitem[Nie et~al.(2026)Nie, Min, Xu, Huang, Song, Shan, Lin, Zhao, Li, and
  Wen]{illada}
Nie, S., Min, Q., Xu, S., Huang, Z., Song, Y., Shan, Y., Lin, Y., Zhao, W.~X.,
  Li, C., and Wen, J.-R.
\newblock Improved large language diffusion models.
\newblock \emph{arXiv preprint arXiv:2606.25331}, 2026.

\bibitem[{NVIDIA}(2025{\natexlab{a}})]{nemotron_nano2}
{NVIDIA}.
\newblock {NVIDIA Nemotron Nano 2}: An accurate and efficient hybrid
  {Mamba-Transformer} reasoning model.
\newblock \emph{arXiv preprint arXiv:2508.14444}, 2025{\natexlab{a}}.

\bibitem[{NVIDIA}(2025{\natexlab{b}})]{nemotron_posttrain}
{NVIDIA}.
\newblock {Nemotron} post-training datasets.
\newblock \url{https://huggingface.co/nvidia}, 2025{\natexlab{b}}.

\bibitem[{NVIDIA}(2025{\natexlab{c}})]{nemotron_pretrain_v21}
{NVIDIA}.
\newblock {Nemotron} pre-training dataset v2.1.
\newblock \url{https://huggingface.co/datasets/nvidia/Nemotron-CC-v2.1},
  2025{\natexlab{c}}.

\bibitem[Peebles \& Xie(2023)Peebles and Xie]{dit}
Peebles, W. and Xie, S.
\newblock Scalable diffusion models with transformers.
\newblock In \emph{ICCV}, 2023.

\bibitem[Penedo et~al.(2024)Penedo, Kydl{\'\i}{\v{c}}ek, Ben~Allal, Lozhkov,
  Mitchell, Raffel, Von~Werra, and Wolf]{fineweb}
Penedo, G., Kydl{\'\i}{\v{c}}ek, H., Ben~Allal, L., Lozhkov, A., Mitchell, M.,
  Raffel, C., Von~Werra, L., and Wolf, T.
\newblock The {FineWeb} datasets: Decanting the web for the finest text data at
  scale.
\newblock In \emph{NeurIPS Datasets and Benchmarks Track}, 2024.

\bibitem[Pillutla et~al.(2021)Pillutla, Swayamdipta, Zellers, Thickstun,
  Welleck, Choi, and Harchaoui]{mauve}
Pillutla, K., Swayamdipta, S., Zellers, R., Thickstun, J., Welleck, S., Choi,
  Y., and Harchaoui, Z.
\newblock {MAUVE}: Measuring the gap between neural text and human text using
  divergence frontiers.
\newblock In \emph{NeurIPS}, 2021.

\bibitem[Potaptchik et~al.(2026)Potaptchik, Yim, Saravanan, Holderrieth,
  Vanden-Eijnden, and Albergo]{discrete_flow_maps}
Potaptchik, P., Yim, J., Saravanan, A., Holderrieth, P., Vanden-Eijnden, E.,
  and Albergo, M.~S.
\newblock Discrete flow maps.
\newblock \emph{arXiv preprint arXiv:2604.09784}, 2026.

\bibitem[{Qwen Team}(2026)]{qwen3_5}
{Qwen Team}.
\newblock {Qwen3.5}.
\newblock \url{https://huggingface.co/Qwen/Qwen3.5-122B-A10B-FP8}, 2026.

\bibitem[Radford et~al.(2019)Radford, Wu, Child, Luan, Amodei, and
  Sutskever]{gpt2}
Radford, A., Wu, J., Child, R., Luan, D., Amodei, D., and Sutskever, I.
\newblock Language models are unsupervised multitask learners.
\newblock \emph{OpenAI blog}, 2019.

\bibitem[Rafailov et~al.(2023)Rafailov, Sharma, Mitchell, Manning, Ermon, and
  Finn]{dpo}
Rafailov, R., Sharma, A., Mitchell, E., Manning, C.~D., Ermon, S., and Finn, C.
\newblock Direct preference optimization: Your language model is secretly a
  reward model.
\newblock In \emph{NeurIPS}, 2023.

\bibitem[Raffel et~al.(2020)Raffel, Shazeer, Roberts, Lee, Narang, Matena,
  Zhou, Li, and Liu]{t5}
Raffel, C., Shazeer, N., Roberts, A., Lee, K., Narang, S., Matena, M., Zhou,
  Y., Li, W., and Liu, P.~J.
\newblock Exploring the limits of transfer learning with a unified text-to-text
  transformer.
\newblock \emph{JMLR}, 21, 2020.

\bibitem[Razin et~al.(2025)Razin, Malladi, Bhaskar, Chen, Arora, and
  Hanin]{likelihood_displacement}
Razin, N., Malladi, S., Bhaskar, A., Chen, D., Arora, S., and Hanin, B.
\newblock Unintentional unalignment: Likelihood displacement in direct
  preference optimization.
\newblock In \emph{ICLR}, 2025.

\bibitem[Rombach et~al.(2022)Rombach, Blattmann, Lorenz, Esser, and
  Ommer]{latent_diffusion}
Rombach, R., Blattmann, A., Lorenz, D., Esser, P., and Ommer, B.
\newblock High-resolution image synthesis with latent diffusion models.
\newblock In \emph{CVPR}, 2022.

\bibitem[Roos et~al.(2026)Roos, Davis, Eijkelboom, Bronstein, Welling, Ceylan,
  Ambrogioni, and van~de Meent]{cat_flow_maps}
Roos, D., Davis, O., Eijkelboom, F., Bronstein, M., Welling, M., Ceylan, I.~I.,
  Ambrogioni, L., and van~de Meent, J.-W.
\newblock Categorical flow maps.
\newblock In \emph{ICML}, 2026.

\bibitem[Sahoo et~al.(2024)Sahoo, Arriola, Schiff, Gokaslan, Marroquin, Chiu,
  Rush, and Kuleshov]{mdlm}
Sahoo, S.~S., Arriola, M., Schiff, Y., Gokaslan, A., Marroquin, E., Chiu,
  J.~T., Rush, A., and Kuleshov, V.
\newblock Simple and effective masked diffusion language models.
\newblock In \emph{NeurIPS}, 2024.

\bibitem[Sahoo et~al.(2025)Sahoo, Deschenaux, Gokaslan, Wang, Chiu, and
  Kuleshov]{duo}
Sahoo, S.~S., Deschenaux, J., Gokaslan, A., Wang, G., Chiu, J., and Kuleshov,
  V.
\newblock The diffusion duality.
\newblock In \emph{ICML}, 2025.

\bibitem[Schiff et~al.(2025)Schiff, Sahoo, Phung, Wang, Boshar, Dalla-torre,
  de~Almeida, Rush, Pierrot, and Kuleshov]{udlm}
Schiff, Y., Sahoo, S.~S., Phung, H., Wang, G., Boshar, S., Dalla-torre, H.,
  de~Almeida, B.~P., Rush, A., Pierrot, T., and Kuleshov, V.
\newblock Simple guidance mechanisms for discrete diffusion models.
\newblock In \emph{ICLR}, 2025.

\bibitem[Schulman(2020)]{schulman_kl}
Schulman, J.
\newblock Approximating {KL} divergence.
\newblock \url{http://joschu.net/blog/kl-approx.html}, 2020.

\bibitem[Shabalin et~al.(2026)Shabalin, Meshchaninov, and Vetrov]{smoothie}
Shabalin, A., Meshchaninov, V., and Vetrov, D.
\newblock {Smoothie}: Smoothing diffusion on token embeddings for text
  generation.
\newblock In \emph{ICML}, 2026.

\bibitem[Shao et~al.(2024)Shao, Wang, Zhu, et~al.]{grpo}
Shao, Z., Wang, P., Zhu, Q., et~al.
\newblock {DeepSeekMath}: Pushing the limits of mathematical reasoning in open
  language models.
\newblock \emph{arXiv preprint arXiv:2402.03300}, 2024.

\bibitem[Tae et~al.(2025)Tae, Ivison, Kumar, and Cohan]{tess2}
Tae, J., Ivison, H., Kumar, S., and Cohan, A.
\newblock {TESS} 2: A large-scale generalist diffusion language model.
\newblock In \emph{Proceedings of the 63rd Annual Meeting of the Association
  for Computational Linguistics (Volume 1: Long Papers)}, pp.\  21171--21188,
  2025.

\bibitem[Tang et~al.(2026)Tang, Dolga, Yoon, and Bogunovic]{wd1}
Tang, X., Dolga, R., Yoon, S., and Bogunovic, I.
\newblock wd1: Weighted policy optimization for reasoning in diffusion language
  models.
\newblock In \emph{ICLR}, 2026.

\bibitem[{Team Olmo} et~al.(2025){Team Olmo}, Ettinger, Bertsch, Kuehl, Graham,
  et~al.]{olmo3}
{Team Olmo}, Ettinger, A., Bertsch, A., Kuehl, B., Graham, D., et~al.
\newblock {Olmo} 3.
\newblock \emph{arXiv preprint arXiv:2512.13961}, 2025.

\bibitem[Toshniwal et~al.(2025)Toshniwal, Du, Moshkov, Kisacanin, Ayrapetyan,
  and Gitman]{openmathinstruct2}
Toshniwal, S., Du, W., Moshkov, I., Kisacanin, B., Ayrapetyan, A., and Gitman,
  I.
\newblock {OpenMathInstruct-2}: Accelerating {AI} for math with massive
  open-source instruction data.
\newblock In \emph{ICLR}, 2025.

\bibitem[Wallace et~al.(2024)Wallace, Dang, Rafailov, Zhou, Lou, Purushwalkam,
  Ermon, Xiong, Joty, and Naik]{diffusion_dpo}
Wallace, B., Dang, M., Rafailov, R., Zhou, L., Lou, A., Purushwalkam, S.,
  Ermon, S., Xiong, C., Joty, S., and Naik, N.
\newblock Diffusion model alignment using direct preference optimization.
\newblock In \emph{CVPR}, 2024.

\bibitem[Walsh et~al.(2025)Walsh, Soldaini, Groeneveld, et~al.]{olmo2}
Walsh, E.~P., Soldaini, L., Groeneveld, D., et~al.
\newblock 2 {OLMo} 2 furious.
\newblock In \emph{COLM}, 2025.

\bibitem[Wang et~al.(2026)Wang, Rashidinejad, Su, et~al.]{spg}
Wang, C., Rashidinejad, P., Su, D., et~al.
\newblock {SPG}: Sandwiched policy gradient for masked diffusion language
  models.
\newblock In \emph{ICLR}, 2026.

\bibitem[Williams(1992)]{reinforce}
Williams, R.~J.
\newblock Simple statistical gradient-following algorithms for connectionist
  reinforcement learning.
\newblock \emph{Machine Learning}, 8:\penalty0 229--256, 1992.

\bibitem[Wu et~al.(2026)Wu, Zhang, Xue, Liu, Diao, Zhu, Luo, Han, and
  Xie]{wu2025fastdllm}
Wu, C., Zhang, H., Xue, S., Liu, Z., Diao, S., Zhu, L., Luo, P., Han, S., and
  Xie, E.
\newblock Fast-d{LLM}: Training-free acceleration of diffusion {LLM} by
  enabling {KV} cache and parallel decoding.
\newblock In \emph{ICLR}, 2026.

\bibitem[Yang et~al.(2025{\natexlab{a}})Yang, Li, Yang, et~al.]{qwen}
Yang, A., Li, A., Yang, B., et~al.
\newblock Qwen3 technical report.
\newblock \emph{arXiv preprint arXiv:2505.09388}, 2025{\natexlab{a}}.

\bibitem[Yang et~al.(2025{\natexlab{b}})Yang, Teng, Zheng, Ding, Huang, Xu,
  Yang, Hong, Zhang, Feng, et~al.]{cogvideox}
Yang, Z., Teng, J., Zheng, W., Ding, M., Huang, S., Xu, J., Yang, Y., Hong, W.,
  Zhang, X., Feng, G., et~al.
\newblock {CogVideoX}: Text-to-video diffusion models with an expert
  transformer.
\newblock In \emph{ICLR}, 2025{\natexlab{b}}.

\bibitem[Yang et~al.(2026{\natexlab{a}})Yang, Guo, Lemercier, et~al.]{sigma}
Yang, Z., Guo, W., Lemercier, J.-M., et~al.
\newblock Large language continuous diffusion models.
\newblock \emph{arXiv preprint arXiv:2610.02665}, 2026{\natexlab{a}}.

\bibitem[Yang et~al.(2026{\natexlab{b}})Yang, Guo, Zhang, Sahoo, Chen, Vahdat,
  Mardani, and Thickstun]{replaid}
Yang, Z., Guo, W., Zhang, S., Sahoo, S.~S., Chen, Y., Vahdat, A., Mardani, M.,
  and Thickstun, J.
\newblock Continuous diffusion scales competitively with discrete diffusion for
  language.
\newblock In \emph{NeurIPS}, 2026{\natexlab{b}}.

\bibitem[Ye et~al.(2025)Ye, Xie, Zheng, Gao, Wu, Jiang, Li, and Kong]{dream}
Ye, J., Xie, Z., Zheng, L., Gao, J., Wu, Z., Jiang, X., Li, Z., and Kong, L.
\newblock Dream 7b: Diffusion large language models.
\newblock \emph{arXiv preprint arXiv:2508.15487}, 2025.

\bibitem[Zhao et~al.(2025)Zhao, Gupta, Zheng, and Grover]{d1}
Zhao, S., Gupta, D., Zheng, Q., and Grover, A.
\newblock d1: Scaling reasoning in diffusion large language models via
  reinforcement learning.
\newblock In \emph{NeurIPS}, 2025.

\bibitem[Zhu et~al.(2026)Zhu, Wang, Nie, Zhang, Wu, Zhou, Lin, Wen, and
  Li]{llada15}
Zhu, F., Wang, R., Nie, S., Zhang, X., Wu, C., Zhou, J., Lin, Y., Wen, J.-R.,
  and Li, C.
\newblock {LLaDA} 1.5: Variance-reduced preference optimization for large
  language diffusion models.
\newblock In \emph{ACL}, 2026.

\end{thebibliography}
\bibliographystyle{icml2027}

\newpage
\appendix
\onecolumn
\section{Noise Schedule}
\label{app:schedule}
\begin{figure}[h]
\centering
\includegraphics[width=0.8\textwidth]{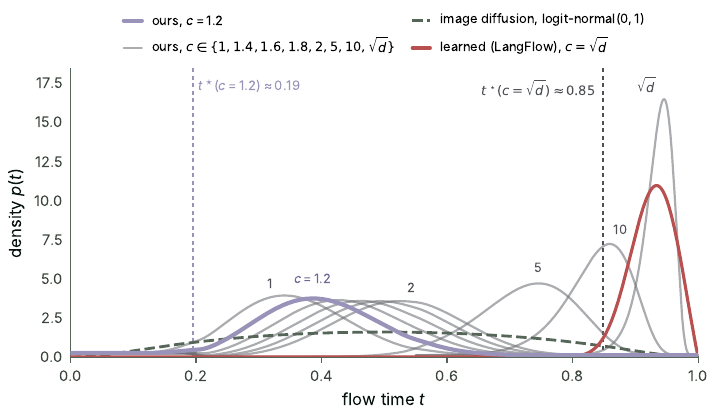}
\caption{\textbf{Training noise-level densities.} Comparison between the image-diffusion
logit-normal$(0, 1)$, our schedule of \autoref{eq:noise-schedule} across the ablation scales
$c \in \{1, 1.2, 1.4, 1.6, 1.8, 2, 5, 10, \sqrt{d_e}\}$, and the learned LangFlow-style schedule at
$c = \sqrt{d_e}$. 
}
\label{fig:noise-density}
\end{figure}

\autoref{fig:noise-density} compares the initial image-diffusion schedule
with that of \autoref{eq:noise-schedule} across our ablation scales
and with the learned LangFlow-style schedule \citep{langflow}.

\paragraph{Hyperparameters.} We use $s = 0.40$, $\alpha_{\mathrm{hi}} =
\alpha_{\mathrm{lo}} = 0.05$, $t_{\mathrm{hi}} = 0.55$ and $t_{\mathrm{lo}} = 0.2$
throughout.

\paragraph{Placing the body relative to $t^\star$.}
We tie the mean $\mu$ of the logit-normal body to the decodability boundary, so that the
training mass follows $t^\star$ when the scale $c$ changes. 
By \autoref{eq:bayes-tstar},
\begin{equation}
  \operatorname{logit}(t^\star) \;=\; \ln \frac{t^\star}{1 - t^\star} \;=\; \ln \frac{c}{r^\star}.
\end{equation}
As a result, changing the scale from the standard $\sqrt{d_e}$ to $c$ shifts the boundary by exactly
$\ln(c / \sqrt{d_e})$ in logit space, independently of $r^\star$. 
Therefore, we shift the body by the same amount,
\begin{equation}
  \mu(c) \;=\; \mu_{\mathrm{ref}} + \ln \frac{c}{\sqrt{d_e}},
  \label{eq:mu-shift}
\end{equation}
where $\mu_{\mathrm{ref}}$ is the mean at the reference scale $c = \sqrt{d_e}$. 
Since $t^\star$ barely depends on $d_e$ at a fixed $c$, we use the same $\mu$ at all model sizes.

\section{Decodability Boundary}
\label{app:tstar}
Consider a single position whose clean token is
$v^\star$. 
Therefore, we can write $x_0 = c\,u_{v^\star}$ with $u_v = \tilde{e}(v) / \lVert \tilde{e}(v)
\rVert$, and $x_t = (1 - t)\,c\,u_{v^\star} + t\,\varepsilon$ with
$\varepsilon \sim \mathcal{N}(0, I_{d_e})$.

\paragraph{Assumptions.} (i) The unit rows $u_v$ behave like independent random
directions in $\mathbb{R}^{d_e}$, so that for $v \neq v^\star$ the overlap
$\rho_v = \langle u_v, u_{v^\star} \rangle$ is approximately $\mathcal{N}(0, 1/d_e)$.
(ii) The vocabulary is large, $|\mathcal{V}| \gg 1$, and the competitor scores are
treated as independent. (iii) Decoding is by the nearest vertex, which, since all
rows have norm $c$, is the token with the largest inner product
$s_v = \langle x_t, u_v \rangle$.

\paragraph{Scores.} The true token scores
$s_{v^\star} = (1 - t)\,c + t\,g_{v^\star}$ with $g_{v^\star} =
\langle \varepsilon, u_{v^\star} \rangle \sim \mathcal{N}(0, 1)$. A competitor scores
\begin{equation}
  s_v = (1 - t)\,c\,\rho_v + t\,g_v,
  \qquad g_v = \langle \varepsilon, u_v \rangle \sim \mathcal{N}(0, 1),
\end{equation}
which under (i) is approximately $\mathcal{N}\big(0,\, t^2 + (1 - t)^2 c^2 / d_e\big)$.

\paragraph{Extreme value.} The maximum of $n$ independent $\mathcal{N}(0, s^2)$
variables concentrates at $s\sqrt{2 \ln n}$ for large $n$. With $n = |\mathcal{V}| - 1
\approx |\mathcal{V}|$, the strongest competitor scores
\begin{equation}
  \max_{v \neq v^\star} s_v \;\approx\; \sqrt{2 \ln |\mathcal{V}|}\;
  \sqrt{t^2 + (1 - t)^2 c^2 / d_e}.
\end{equation}

\paragraph{Boundary.} Nearest-vertex decoding succeeds when the signal of the true
token exceeds the strongest competitor. The true token's own noise $t\,g_{v^\star}$
is of order $t$, whereas the competitor maximum grows as $t\sqrt{2 \ln
|\mathcal{V}|}$. 
Therefore, we neglect it at our vocabulary size. 
Setting
$(1 - t)\,c = \sqrt{2 \ln |\mathcal{V}|}\,\sqrt{t^2 + (1 - t)^2 c^2 / d_e}$ and
writing $r = (1 - t)\,c / t$ for the signal-to-noise ratio gives
\begin{equation}
  r^2 = 2 \ln |\mathcal{V}| \left(1 + \frac{r^2}{d_e}\right)
  \quad\Longrightarrow\quad
  r^\star = \sqrt{2 \ln |\mathcal{V}|}\left(1 - \frac{2 \ln |\mathcal{V}|}{d_e}\right)^{-1/2}.
\end{equation}
Solving $(1 - t)\,c / t = r^\star$ for $t$ yields
\begin{equation}
  t^\star = \frac{1}{1 + r^\star / c} = \frac{1}{1 + B},
  \qquad B = \frac{\sqrt{2 \ln |\mathcal{V}|}}{c}
  \left(1 - \frac{2 \ln |\mathcal{V}|}{d_e}\right)^{-1/2},
\end{equation}
which is \autoref{eq:bayes-tstar}. For $t < t^\star$ the true token wins the readout
from the evidence alone.
However, for $t > t^\star$ a random competitor typically outscores
it, and the language prior must supply the answer. 
Equivalently, the boundary is a
critical log-SNR $\lambda^\star = 2 \ln r^\star$, independent of $c$, which is the
horizontal line in \autoref{fig:snr-tstar}a.
\nobreak\hfill\rule{0.5em}{0.5em}

\noindent We validate the boundary empirically in \autoref{fig:snr-tstar}b, without the denoiser.
Specifically, we sample $8{,}192$ tokens
from held-out FineWeb-Edu text, noise each embedding $x_0 = c\,u_{v^\star}$ independently to $x_t$ at different
levels of $t$, and decode it by the nearest vertex. 
For encoding the tokens, we used both the learned embedding tables of the $c = 1.2$ and
$c = \sqrt{d_e}$ runs and, as a control, random unit rows as at initialization.
For both scales and both tables, recovery collapses within a narrow band around the predicted $t^\star$.

\section{Training}
\label{app:training}
All stages use AdamW with $\beta = (0.9, 0.95)$, weight decay $0.1$ and gradient
clipping at $1.0$.
\autoref{tab:hparams}
lists the settings that differ between stages. 

\begin{table}[h]
\centering
\caption{\textbf{Training settings per stage.} Positions per sequence count both
the clean and the noisy copy under semi-AR packing.}
\label{tab:hparams}
\resizebox{\textwidth}{!}{%
\begin{tabular}{l cccc}
\bflheadrow \bflth{} & \bflth{Small-scale (Sec.~\ref{sec:recipe})} & \bflth{Pre-training} & \bflth{Mid-training} & \bflth{SFT} \\
Model                 & $12 \times 768$, $\sim$360M & \multicolumn{3}{c}{$34 \times 3584$, $56$ heads, $8$B excl.\ embedding and head} \\
\bflzebra Block size $C$ & -- (full sequence) & $32$, variable first block & $32$, variable first block & $128$ \\
Positions per sequence & $2048$ & $4096$ & $10{,}240$ & $16{,}384$ \\
\bflzebra Training budget & $10.5$B tokens & $0.82$T tokens & $200$B tokens & $4.7$B supervised tokens \\
Learning rate         & $3\!\times\!10^{-4}$, warmup--stable--decay & $3\!\times\!10^{-4}$, warmup--stable--decay & $1.5\!\times\!10^{-4} \to 0$, linear & $2\!\times\!10^{-5}$, warmup--stable--decay \\
\bflzebra EMA decay   & $0.999$ & $0.9999$ & $0.9999$ & $0.999$ \\
Self-conditioning $p$ & $0.5$ & $0.5$ & $0.5$ & $0.5$ \\
\bflzebra Self-flow   & ablated & on & off & off \\
\bottomrule
\end{tabular}%
}
\end{table}

\paragraph{Data.}
We exclusively rely on open-source data for all training stages of our models.
Specifically, the small-scale models of \autoref{sec:recipe} train on FineWeb-Edu
\citep{fineweb}.
The 8B model uses a mixture of datasets as depicted in \autoref{tab:data-pretrain} and \autoref{tab:data-mid-sft}.
It is worth noting that we decontaminated the math and code training data against the test sets of GSM8K, MATH, HumanEval,
and MBPP with 13-gram overlap.
Specifically, math rows are dropped when their problem contains
at least $50\%$ of the 13-grams of a test problem, whereas code rows are dropped when they share any 13-gram with a
benchmark prompt or solution.

\begin{table}[h]
\centering
\caption{\textbf{Pre-training data mixture} of FLUNG~8B.}
\label{tab:data-pretrain}
\small
\begin{tabular}{l l r}
\bflheadrow \multicolumn{3}{l}{\bflth{Pre-training ($\approx 0.82$T tokens)}} \\
Web & Nemotron-CC v2, high quality \citep{nemotron_nano2} & $36\%$ \\
\bflzebra & Nemotron-CC v2, high-quality synthetic & $10\%$ \\
 & Nemotron-CC v2, diverse QA & $8\%$ \\
\bflzebra & Nemotron-CC v2.1, high quality \citep{nemotron_pretrain_v21} & $6\%$ \\
 & FinePDFs-Edu, English \citep{finepdfs} & $3\%$ \\
\bflzebra Code & Nemotron-Pretraining-Code v1, synthetic \citep{nemotron_nano2} & $15\%$ \\
 & Nemotron-Pretraining-Code v2, synthetic \citep{nemotron_pretrain_v21} & $6\%$ \\
\bflzebra & Nemotron-CC-Code v1 \citep{nemotron_pretrain_v21} & $3\%$ \\
 & Stack-Edu \citep{smollm2}, from Dolmino & $1\%$ \\
\bflzebra Math & Nemotron-CC-Math v1, 4+ \citep{nemotron_nano2} & $9\%$ \\
 & FineMath-4+ \citep{smollm2} & $2\%$ \\
\bflzebra & OpenMathInstruct-2 \citep{openmathinstruct2} & $1\%$ \\
\bottomrule
\end{tabular}
\end{table}

\begin{table}[h]
\centering
\caption{\textbf{Mid-training and SFT data mixtures} of FLUNG~8B.
Dolmino sources are from the Dolma 3 Dolmino mix \citep{dolma3_dolmino}.
}
\label{tab:data-mid-sft}
\footnotesize
\setlength{\tabcolsep}{2.8pt}
\begin{minipage}[t]{0.47\textwidth}
\centering
\resizebox{\linewidth}{!}{%
\begin{tabular}[t]{l l r}
\bflheadrow \multicolumn{3}{l}{\bflth{Mid-training ($200$B tokens)}} \\
Code & Dolmino Stack-Edu, Python & $2.5\%$ \\
\bflzebra & Dolmino Stack-Edu & $5.5\%$ \\
 & Dolmino CraneCode & $9.0\%$ \\
\bflzebra & Nemotron-Pretraining-Code v1 (replay) \citep{nemotron_nano2} & $11.4\%$ \\
Math & Dolmino Math & $11.5\%$ \\
\bflzebra & Dolmino CraneMath & $5.0\%$ \\
 & Dolmino MegaMatt & $2.2\%$ \\
\bflzebra & Dolmino TinyMATH, MIND / PoT & $1.8\%$ \\
 & Nemotron-CC-Math v1, 4+ (replay) \citep{nemotron_nano2} & $3.0\%$ \\
\bflzebra & FineMath-4+ \citep{smollm2} & $3.0\%$ \\
 & OpenMathInstruct-2 \citep{openmathinstruct2} & $5.0\%$ \\
\bflzebra & Nemotron-Math v2 \citep{nemotron_posttrain} & $2.5\%$ \\
Web & Dolmino CC, high quality & $3.0\%$ \\
\bflzebra & Dolmino STEM-heavy crawl & $3.0\%$ \\
 & Nemotron-CC v2 / v2.1, high q.\ (replay) \citep{nemotron_nano2, nemotron_pretrain_v21} & $12.6\%$ \\
\bflzebra QA & Nemotron-CC v2.1, diverse QA \citep{nemotron_pretrain_v21} & $9.0\%$ \\
 & Dolmino Nemotron synthetic QA & $2.5\%$ \\
\bflzebra & Dolmino Wiki-to-RCQA & $1.5\%$ \\
Instr. & Dolmino FLAN & $4.5\%$ \\
\bflzebra & Dolmino T\"ulu 3 SFT & $1.5\%$ \\
\bottomrule
\end{tabular}%
}
\end{minipage}\hfill
\begin{minipage}[t]{0.51\textwidth}
\centering
\resizebox{\linewidth}{!}{%
\begin{tabular}[t]{l l r}
\bflheadrow \multicolumn{3}{l}{\bflth{SFT}} \\
Code & OpenCodeInstruct \citep{opencodeinstruct} & $35\%$ \\
\bflzebra  & OpenCodeReasoning \citep{opencodereasoning} & $2\%$ \\
Math & Nemotron-Math v2 \citep{nemotron_posttrain} & $21\%$ \\
\bflzebra  & OpenMathInstruct-2 \citep{openmathinstruct2} & $11\%$ \\
Chat & Nemotron Instruction-Following-Chat v1 \citep{nemotron_posttrain} & $24\%$ \\
\bflzebra  & T\"ulu 3 SFT mixture \citep{tulu3} & $4\%$ \\
 & SmolTalk creative writing \citep{smollm2} & $1.5\%$ \\
\bflzebra  & Nemotron safety \citep{nemotron_posttrain} & $0.2\%$ \\
Science & Nemotron-Science v1 \citep{nemotron_posttrain} & $1\%$ \\
\bottomrule
\end{tabular}%
}
\end{minipage}
\end{table}

\section{Sampling and Evaluation}
\label{app:eval}
\paragraph{Sampler.} 
Unless stated otherwise, the generative evaluations use $128$
steps per block on a linear time grid and the SDE sampler from below with $\gamma = 5$,
temperature $0.3$, top-$p$ $0.9$ and self-conditioning guidance $\omega = 1.5$.
However, distilled models are sampled with $\omega = 1$.
For the small-scale ablations of \autoref{sec:recipe}, 
we instead use a $64$-step Euler ODE whose timesteps are sampled from the
training noise distribution so that the inference steps 
shift with the schedule across scales $c$, and follow the fitted Gumbel 
quantiles for the learned schedule.

We also introduce the idea of early stopping (ES) to 
further reduce the number of denoising steps.
In a nutshell, a block stops denoising once the argmax of its readout over
all $C$ positions does not change for $n = 4$ consecutive steps. 
The block then commits that argmax and the next block starts. 
We summarize the sampling configuration of every model in \autoref{tab:sampling}.

\begin{table}[t]
\centering
\caption{\textbf{Summary of the sampling configuration} for every model in the paper.
ES stands for early stopping.
}
\label{tab:sampling}
\small
\setlength{\tabcolsep}{3pt}
\begin{tabular}{l cccccc l}
\bflheadrow \bflth{FLUNG} & \bflth{Sampler} & \bflth{Time grid} & \bflth{Steps / block} & \bflth{Block $C$} & \bflth{SC-CFG $\omega$} & \bflth{$T$ / top-$p$} & \bflth{Block ends} \\
Small-scale (\autoref{sec:recipe}) & ODE & training quantiles & $64$ & full sequence & $1$ & $1.0$ / $0.9$ & full grid \\
\bflzebra 1B (\autoref{sec:matched-cmp}) & SDE & linear & $128$, $64$, $32$, $16$ & $128$ & $1$ & $0.3$ / $0.9$ & full grid \\
8B base (\autoref{sec:scaling}) & SDE & linear & $128$ & $32$ & $1.5$ & $0.3$ / $0.9$ & full grid \\
\bflzebra 8B SFT teacher (\autoref{sec:sft}) & SDE & linear & $128$ & $128$ & $1.5$ & $0.3$ / $0.9$ & full grid \\
8B distilled (\autoref{sec:distill}) & SDE & linear & $64$ or $32$ & $128$ & $1$ (distilled) & $0.3$ / $0.9$ & full grid or ES \\
\bottomrule
\end{tabular}
\end{table}

\paragraph{SDE sampler.} 
Each step from grid level $t$ to $t' < t$ first moves the
state back to a noisier level $t_s$ following
\begin{equation}
  a = \mathrm{clip}\big(1 - \gamma\,(t - t'),\, 0,\, 1\big), \qquad
  t_s = 1 - a\,(1 - t), \qquad
  x_{t_s} = a\,x_t + \sqrt{t_s^2 - a^2 t^2}\; z, \quad z \sim \mathcal{N}(0, I),
  \label{eq:sde-backtrack}
\end{equation}
which preserves the marginal of the linear path:
$x_{t_s} \mid x_0 \sim \mathcal{N}\big((1 - t_s)\,x_0,\, t_s^2 I\big)$ whenever
$x_t \mid x_0 \sim \mathcal{N}\big((1 - t)\,x_0,\, t^2 I\big)$. The denoiser then
predicts $\hat{x}_0$ from $(x_{t_s}, t_s)$, and the state arrives at $t'$ with
fresh noise,
\begin{equation}
  x_{t'} = (1 - t')\,\hat{x}_0 + t'\,\varepsilon', \qquad
  \varepsilon' \sim \mathcal{N}(0, I),
  \label{eq:sde-arrival}
\end{equation}
except at the last step, which decodes $\hat{x}_0$. 

\paragraph{Multiple-choice benchmarks.}\label{app:mc} 
Since a continuous flow model has no tractable token
log-likelihood, we leverage our semi-autoregressive training setup to score multiple-choice options with a 
chain-rule estimate. 
For a context $w_{<P}$ and an option $w_{P:P+N}$, the conditional of each option token
$w_j$ is read from a forward pass that sees the clean copy of $w_{<j}$ on the training block grid and a
$C$-token block starting at position $j$ held at pure noise ($t = 1$).
Then, $\log p(w_j \mid w_{<j})$ is the log-softmax of the readout at the first position of that block, 
and the option score is $\sum_{j=P}^{P+N-1} \log p(w_j \mid w_{<j})$. 

As can be seen in~\autoref{tab:cmp1b-mc}, at 1B scale the autoregressive model leads on every task except TruthfulQA,
and our model trails masked diffusion on all of them. 
We attribute most of this gap to the likelihood estimate rather than to the model. 
Since each conditional is read at the first position of a block held at $t = 1$, the model is asked to
predict the next token from the clean context alone. 
Whereas an autoregressive model is trained on exactly this query at every position,
our model sees it only at the first position of the block when the latter is close to pure noise.
This, however, rarely happens with our noise schedule of 
\autoref{eq:noise-schedule}, which puts about $1\%$ of the blocks above $t = 0.9$. 
Masked diffusion is less affected, for two reasons. 
Its uniform masking rate puts $10\%$ of the blocks above $t = 0.9$, and a masked position is the same mask token at every rate.

On the other hand, as shown in \autoref{tab:results-base-8b-mc}, our 8B model is more competitive with discrete diffusion models
despite being trained on a significantly smaller amount of data.

\bflunboxednextfloat
\begin{table}[h]
\noindent\makebox[\textwidth][c]{%
\begin{bflpanel}[width=\dimexpr0.4077\textwidth-0.4077\dimexpr22pt\relax+16pt\relax, equal height group=mc, valign=bottom]
\centering
\caption{\textbf{Matched 1B models} on multiple-choice benchmarks.
}
\label{tab:cmp1b-mc}
\begin{adjustbox}{totalheight=\bflmcheight}%
\begin{tabular}{l O cc}
\bflheadrow \bflth{Model} & \multicolumn{1}{c}{\bflth{FLUNG 1B}} & \bflth{MDM 1B} & \bflth{AR 1B} \\
                 & Flow & DD & AR \\
Tokens  & \multicolumn{3}{c}{120B} \\
\midrule
MMLU       & 25.8\sh{5} & \underline{27.8}\sh{5} & \textbf{34.6}\sh{5} \\
\bflzebra ARC-E      & 56.6\sh{0} & \underline{61.6}\sh{0} & \textbf{69.4}\sh{0} \\
ARC-C      & 28.7\sh{0} & \underline{31.2}\sh{0} & \textbf{39.1}\sh{0} \\
\bflzebra HellaSwag  & 40.2\sh{0} & \underline{46.3}\sh{0} & \textbf{57.4}\sh{0} \\
TruthfulQA & 39.3\sh{0} & \textbf{41.5}\sh{0} & \underline{41.1}\sh{0} \\
\bflzebra WinoGrande & 52.3\sh{5} & \underline{53.4}\sh{5} & \textbf{58.2}\sh{5} \\
PIQA       & 66.7\sh{0} & \underline{68.6}\sh{0} & \textbf{72.0}\sh{0} \\
\bflzebra GPQA       & 22.8\sh{5} & \underline{23.4}\sh{5} & \textbf{25.0}\sh{5} \\
\bottomrule
\end{tabular}%
\end{adjustbox}
\end{bflpanel}\hspace{6pt}%
\begin{bflpanel}[width=\dimexpr0.5923\textwidth-0.5923\dimexpr22pt\relax+16pt\relax, equal height group=mc, valign=bottom]
\centering
\caption{\textbf{Pre-trained} (base) models at the $\sim$8B scale on multiple-choice benchmarks.
}
\label{tab:results-base-8b-mc}
\begin{adjustbox}{totalheight=\bflmcheight}%
\begin{tabular}{l O ccc}
\bflheadrow \bflth{Model} & \multicolumn{1}{c}{\bflth{FLUNG 8B}} & \bflth{LLaDA 8B} & \bflth{Dream 7B} & \bflth{LLaMA3 8B} \\
                 & Flow  & DD & DD & AR \\
Tokens  & 1T & 2.3T & 18T + 0.6T & 15T \\
\midrule
MMLU       & 48.6\sh{5} & \underline{65.9}\sh{5} & \textbf{69.5}\sh{5} & 65.4\sh{5}  \\
\bflzebra ARC-E      & \underline{77.2}\sh{0} & --         & \textbf{83.9}\sh{0} & --  \\
ARC-C      & 46.6\sh{0} & 45.9\sh{0} & \textbf{59.8}\sh{0} & \underline{53.1}\sh{0}  \\
\bflzebra HellaSwag  & 64.4\sh{0} & 70.5\sh{0} & \underline{73.3}\sh{0} & \textbf{79.1}\sh{0}  \\
TruthfulQA & \underline{45.4}\sh{0} & \textbf{46.1}\sh{0} & --         & 44.0\sh{0}  \\
\bflzebra WinoGrande & 63.5\sh{5} & \underline{74.8}\sh{5} & 74.5\sh{5} & \textbf{77.3}\sh{5}  \\
PIQA       & 74.1\sh{0} & 73.6\sh{0} & \underline{75.8}\sh{0} & \textbf{80.6}\sh{0}  \\
\bflzebra GPQA       & \underline{29.0}\sh{5} & 25.2\sh{5} & \textbf{36.6}\sh{5} & 25.9\sh{5}  \\
\bottomrule
\end{tabular}%
\end{adjustbox}
\end{bflpanel}}%
\end{table}

\section{Post-Training}
\label{app:post}

\subsection{Deriving the Offline RL Loss}
\label{app:dpo-derivation}

We obtain \autoref{eq:dpo} from DPO by replacing the intractable log-likelihood of an answer with
the log-probability of a single readout of the model (\autoref{eq:one-step}). Throughout,
the prompt and preceding clean answer blocks are held fixed and omitted from the notation, and
reference quantities replace $\theta$ with $\mathrm{ref}$.

\paragraph{The DPO loss.}
Given preference pairs $(y_w, y_l) \sim \mathcal{D}$ and $\ell_\beta(z) = -\log\sigma(\beta z)$, DPO
\citep{dpo} minimizes
\begin{equation}
\mathcal{L}_{\mathrm{DPO}}(\theta) = \mathbb{E}_{(y_w, y_l)\sim\mathcal{D}}\big[\ell_\beta(m_\theta)\big], \qquad m_\theta = \log\frac{\pi_\theta(y_w)}{\pi_{\mathrm{ref}}(y_w)} - \log\frac{\pi_\theta(y_l)}{\pi_{\mathrm{ref}}(y_l)}.
\label{eq:dpo-pi}
\end{equation}

\paragraph{One-step log-likelihood proxy.}
Following d1 \citep{d1} and Diffusion-DPO \citep{diffusion_dpo}, we replace the intractable log-likelihood
of an answer by a single-pass training loss at a sampled noise level.
For a $C$-token block $y \in \mathcal{V}^C$ with frozen embeddings $e(y) \in \mathbb{R}^{C \times
d_e}$ and categorical readout $p_{\theta,t}(z \mid x) = \prod_{l=1}^{C} p^l_{\theta,t}(z^l \mid x)$
at noise level $t \in (0, 1]$, the per-block cross-entropy energy at a forward-noised state
(\autoref{eq:prelim-ce}) is
\begin{equation}
\hat E_\theta(y; t, \varepsilon) = -\log p_{\theta,t}\big(y \mid (1-t)\,e(y) + t\,\varepsilon\big), \qquad \varepsilon \sim \mathcal{N}(0, I).
\label{eq:energy-def}
\end{equation}
We draw one $(t, \varepsilon)$ per prompt and reuse it for every energy that enters the same loss term, i.e.,
for the policy and the reference model, and for both answers of a DPO pair or all rollouts of a GRPO group,
so that the noise of the single draw cancels in their differences. 
At this draw, we approximate a block's log-likelihood by
\begin{equation}
\log\pi_\theta(y) \;\approx\; -\hat E_\theta(y; t, \varepsilon) = \sum_{l=1}^{C}\log p^l_{\theta,t}\big(y^l \mid (1-t)\,e(y) + t\,\varepsilon\big),
\label{eq:one-step}
\end{equation}
and sum over blocks, conditioning each on its clean preceding blocks and the prompt.
In fact, we draw $t \ge t_{\min}$ to stay above the decodability boundary below which
the noisy state alone determines each token and the energy carries no signal. 
Substituting \autoref{eq:one-step} into \autoref{eq:dpo-pi} yields the one-draw margin
\begin{equation}
\hat M(t, \varepsilon) = \big[\hat E_{\mathrm{ref}} - \hat E_\theta\big](y_w; t, \varepsilon) - \big[\hat E_{\mathrm{ref}} - \hat E_\theta\big](y_l; t, \varepsilon),
\label{eq:margin}
\end{equation}
and objective
$\mathbb{E}_{(y_w,y_l)\sim\mathcal{D}}\,\mathbb{E}_{t,\varepsilon}\big[\ell_\beta\big(\hat
M(t,\varepsilon)\big)\big]$, giving the preference term of \autoref{eq:dpo}.

\subsection{Preference Optimization}
\label{app:dpo}

\bflkeeprownext
\begin{table}[t]
\centering
\caption{\textbf{DPO data.} Decontaminated preference pairs of the DPO training stage.}
\label{tab:envs-short}
\small
\begin{tabular}{l l r}
\bflheadrow \bflth{Environment} & \bflth{Signal} & \bflth{DPO pairs} \\
\bflgroup{2}{Code and math} & $453$k \\
\rowcolor{white} Function completion & unit tests in a sandbox & $44.5$k \\
\bflzebra Function synthesis & unit tests in a sandbox & $239$k \\
\rowcolor{white} Grade-school math & reference answer & $48.6$k \\
\bflzebra Competition math & reference answer & $121$k \\
\midrule
\bflgroup{2}{Chat} & $748$k \\
\rowcolor{white} General chat & LLM judge & $495$k \\
\bflzebra Safety & LLM judge & $27.0$k \\
\rowcolor{white} Factual QA & gold answer, abstention-aware & $189$k \\
\bflzebra Fictitious entity / false premise & refusal / correction & $27.6$k / $9.3$k \\
\bottomrule
\end{tabular}
\end{table}

\paragraph{Preference pairs.}

For each prompt, we sample multiple completions from a distilled model using 32 steps per block
and construct at most one pair $(y_w, y_l)$ out of these completions.
Specifically, code completions run against unit tests in a sandbox. 
We choose $y_w$ as the sample that passes all tests, and $y_l$ as the failing sample with the highest test-pass fraction.
On the other hand, math completions are checked against the reference answer, requiring $y_l$ to
reach a parsed but incorrect final answer. 
Finally, chat completions are rated by Qwen3.5-122B-A10B \citep{qwen3_5}.
We select $y_w$ as a model sample rated $\ge 7/10$ (falling back to the reference answer or a
judge-verified rewrite), and $y_l$ as a sample rated $\le 4/10$, a judge-verified corrupted edit, or
a rule-flagged degeneration. 
Before training, we decontaminate all candidate pairs against our downstream and internal evaluation 
suites using exact and $n$-gram overlap, MinHash, code-assertion matching, and dense semantic retrieval.
\paragraph{Implementation details.}
We split a completion $y$ into its blocks $\{y_i\}_{i=1}^B$ and compute the energy as
\begin{equation}
\begin{aligned}
E_\theta(y) &= -\frac{1}{BC}\sum_{b=1}^{B}\sum_{l=1}^{C} \,\log p^l_{\theta,s_{k_b}}\big(y_b^l \mid x_b\big), \quad
x_b = (1 - s_{k_b})\,e(y_b) + s_{k_b}\,\varepsilon_b,
\end{aligned}
\label{eq:energy}
\end{equation}
evaluated in a single parallel pass across all blocks.
We denote by $s_{k_b} = 1 - a_{k_b}(1 - t_{k_b})$ the backtracked node from $t_{k_b} \ge t_{\min}$
as in the SDE sampler of \autoref{eq:sde-backtrack}.
Taking expectations in \autoref{eq:dpo} over $(y_w, y_l) \sim \mathcal{D}$ and per-block draws
$(k_b, \varepsilon_b)$ gives the training objective.

\paragraph{Training.}

We train two DPO models, each initialized from and regularized toward its own frozen flow-map
student, and average their weights uniformly: a general model trained across all categories of
\autoref{tab:envs-short} with a batch size of $1{,}024$ and $\lambda = 0.3$, and a chat-focused
model trained on conversational pairs with a smaller batch size of $128$ and weaker anchor
$\lambda = 0.15$ to preserve open-ended generation quality.
Both use AdamW with learning rate $10^{-6}$, $\beta = 1$, and $t_{\min} = 0.4$ on a 64-step linear grid, and update all parameters except the token embeddings.

\subsection{Reinforcement Learning}
\label{app:rl}

\paragraph{Objective.}
We optimize \autoref{eq:rl} using REINFORCE \citep{reinforce} with $-E_\theta$ in place of $\log\pi_\theta$
as in \autoref{eq:one-step}. 
With this proxy, the clipped policy objective of GRPO \citep{grpo} reads
\begin{equation*}
  -\frac{1}{N}\sum_{i=1}^{N} \min\big(\rho_i A_i,\, \mathrm{clip}(\rho_i, 1-c, 1+c)\,A_i\big), \qquad
  \rho_i = \exp\big(E_{\theta_{\mathrm{old}}}(y_i) - E_\theta(y_i)\big).
\end{equation*}
Since we use $\theta_{\mathrm{old}}$ to generate the rollouts and take a single optimizer step per batch of rollouts,
we have $\theta = \theta_{\mathrm{old}}$ and therefore $\rho_i = 1$. 
As a result, the clipping becomes inactive, and the gradient
$\frac{1}{N}\sum_i A_i \nabla_\theta E_\theta(y_i)$ equals that of the first term of \autoref{eq:rl}. 
The penalty $k(d_i) = e^{d_i} - d_i - 1$ in the second term of \autoref{eq:rl} is computed on the energy drift
$d_i = E_\theta(y_i) - E_{\mathrm{ref}}(y_i)$ and constitutes the $k_3$ estimator of the KL divergence \citep{schulman_kl}
with $\log\pi \approx -E$.
In practice, we set its weight $\eta$ per environment as defined in \autoref{tab:rl-envs}.
Correct or premise-correcting factual rollouts with positive advantage additionally receive a cross-entropy anchor $\lambda_a E_\theta(y_i)$ with $\lambda_a = 0.2$ (the factual anchor in \autoref{alg:grpo}).
As in DPO, the energy of \autoref{eq:energy} uses the 64-step grid with an environment-specific floor $t_{k_b} \ge t_{e}^{\min}$.
We share $(k_b, \varepsilon_b)$ across the $G = 8$ rollouts of a prompt and between $\theta$ and
$\mathrm{ref}$.
Finally, we summarize one step of GRPO in \autoref{alg:grpo}.

\begin{algorithm}[t]
\caption{One step of GRPO with the one-step log-likelihood proxy for a language flow model.}
\label{alg:grpo}
\begin{algorithmic}[1]
\Require policy $\theta$, frozen reference, environments $e$ with prompt pools $\mathcal{D}_e$, quotas
$n_e$, rewards $R_e$, KL weights $\eta_e$ and energy noise floors $t_e^{\min}$
\State Draw $n_e$ prompts from each $\mathcal{D}_e$ \Comment{$\sum_e n_e = 512$}
\For{each prompt $x$ of environment $e$}
  \State Sample $y_1, \dots, y_G$ with the policy of the previous step \Comment{$G = 8$, $32$-step SDE sampler}
  \State $r_i \gets R_e(x, y_i)$, with degenerate answers set to the lowest reward
  \State $\sigma \gets \big(G^{-1}\sum_j (r_j - \bar r)^2\big)^{1/2}$;
         $A_i \gets (r_i - \bar r)/\sigma$ if $\sigma > 10^{-6}$, else $A_i \gets 0$
\EndFor
\State Per block $b$, draw grid index $k_b$ ($t_{k_b} \ge t_e^{\min}$) and noise $\varepsilon_b$, shared within each prompt group
\State $E_i \gets E_\theta(y_i)$ and $E^{\mathrm{ref}}_i \gets E_{\mathrm{ref}}(y_i)$ \Comment{\autoref{eq:energy}}
\State Take one AdamW step on \autoref{eq:rl} plus the factual anchor
\end{algorithmic}
\end{algorithm}

\paragraph{Training.}
We initialize the policy and the frozen reference both from the DPO model and keep the token embeddings frozen.
At each step, we draw a fixed number of prompts per environment for a total of $512$ per step.
\autoref{tab:rl-envs} lists the rewards and settings of each environment.
All RL prompt pools undergo the same decontamination as DPO, and unanswerable prompts are paired with answerable counterparts to prevent blanket refusal.
We train for $1{,}000$ steps with AdamW using a learning rate of $2 \times 10^{-6}$ 
and sample the rollouts according to \autoref{tab:sampling} with $32$ steps per block.
The reported model is the checkpoint from the last step without checkpoint selection.

\begin{table}[h]
\centering
\caption{\textbf{RL environments and settings.} The judge is Qwen3.5-122B-A10B \citep{qwen3_5}.}
\label{tab:rl-envs}
\small
\setlength{\tabcolsep}{4pt}
\begin{tabular}{l >{\raggedright\arraybackslash}p{0.38\textwidth} r r r r}
\bflheadrow \bflth{Environment} & \multicolumn{1}{l}{\bflth{Reward}} & \bflth{RL prompts} & \bflth{Max tok.} & \bflth{KL $\eta_e$} & \bflth{$t_e^{\min}$} \\
Function completion & fraction of passing unit tests & 64k & 512 & 0.1 & 0.7 \\
\bflzebra Function synthesis & fraction of passing unit tests & 64k & 256 & 0.1 & 0.7 \\
Grade-school math & $1$ if the answer is correct, else $0$ & 64k & 512 & 0.1 & 0.7 \\
\bflzebra Competition math & $1$ if the boxed answer is correct, else $0$ & 129k & 1,024 & 0.1 & 0.7 \\
General chat & judge + reward model \citep{skywork_reward_v2} + length reg. & 72k & 1,024 & 0.15 & 0.4 \\
\bflzebra Factual QA & $\pm 1$ for correct / wrong, $0$ for abstaining & 13.5k & 1,024 & 1.0 & 0.4 \\
Fictitious entity & $+1$ abstain, $-1$ fabricate & 6.7k & 1,024 & 0.5 & 0.4 \\
\bflzebra False premise & $+1$ correct the premise, $0$ abstain, $-1$ accept & 2.5k & 1,024 & 0.5 & 0.4 \\
Instruction following & $0.7 \times$ satisfied constraints $+\ 0.3 \times$ judge score & 19.6k & 1,024 & 0.5 & 0.4 \\
\bottomrule
\end{tabular}
\end{table}

\section{Qualitative Examples}
\label{app:qual}
We show conversations with the final post-trained FLUNG 8B sampled with $64$ steps per block and early
stopping.

\begin{figure}[h!]
\footnotesize
\bflchatuser{Prove that $\sqrt{2}$ is not a rational number.}
\begin{bflchatbot}
To prove that $\sqrt{2}$ is not a rational number, we can use a proof by contradiction.

Assume $\sqrt{2}$ is a rational number, which means it can be expressed as a fraction $a/b$, where $a$ and $b$
are integers with no common factors other than $1$ (i.e., the fraction is in lowest terms).
Then, $\sqrt{2} = a/b$. Squaring both sides gives $2 = a^2/b^2$, and multiplying both sides by $b^2$ gives
\[
  2b^2 = a^2.
\]
This implies that $a^2$ is even, which means $a$ is even (since the square of an odd number is odd). Let $a = 2k$
for some integer $k$. Substituting $a = 2k$ into the equation $2b^2 = a^2$ gives $2b^2 = (2k)^2 = 4k^2$, and
dividing both sides by $2$ gives
\[
  b^2 = 2k^2.
\]
This implies that $b^2$ is even, which means $b$ is even. Let $b = 2m$ for some integer $m$.

Now, we have shown that both $a$ and $b$ are even, which means they have a common factor of $2$. This contradicts
our assumption that the fraction $a/b$ is in lowest terms.

Therefore, our assumption that $\sqrt{2}$ is a rational number must be false, and $\sqrt{2}$ is not a rational
number.
\end{bflchatbot}
\caption{\textbf{A short proof} of the irrationality of $\sqrt{2}$.}
\label{fig:qual-sqrt2}
\end{figure}

\begin{figure}[h!]
\footnotesize
\bflchatuser{Who is the current king of the City of Freiburg, Germany?}
\begin{bflchatbot}
The current king of the City of Freiburg, Germany, does not exist, as Freiburg is not a city with a royal status.
\end{bflchatbot}
\caption{\textbf{A false-premise question.} FLUNG rejects the premise instead of inventing an answer.}
\label{fig:qual-premise}
\end{figure}

\begin{figure}[h!]
\footnotesize
\renewcommand{\bflchatcodesize}{\fontsize{6.2}{7.4}\selectfont}
\begin{minipage}[t]{0.49\linewidth}
\bflchatuser{What are the roots of a generic second degree polynomial?}
\begin{bflchatbot}
A generic second degree polynomial is of the form $ax^2 + bx + c = 0$, where $a$, $b$, and $c$ are
constants, and $a \neq 0$. The roots of this polynomial can be found using the quadratic formula:
\[
  x = \frac{-b \pm \sqrt{b^2 - 4ac}}{2a}
\]
The term under the square root, $b^2 - 4ac$, is called the discriminant. It determines the nature of the
roots:
\begin{itemize}
  \item If $b^2 - 4ac > 0$, the polynomial has two distinct real roots.
  \item If $b^2 - 4ac = 0$, the polynomial has one real root, also known as a repeated root.
  \item If $b^2 - 4ac < 0$, the polynomial has two complex conjugate roots.
\end{itemize}
\end{bflchatbot}
\bflchatuser{Write a python program that computes these.}
\begin{bflchatbot}
Sure, here's a Python program that computes the roots of a second-degree polynomial using the quadratic
formula:
\begin{bflchatcode}
import math

def find_roots(a, b, c):
    discriminant = b**2 - 4*a*c
    if discriminant > 0:
        root1 = (-b + math.sqrt(discriminant)) / (2*a)
        root2 = (-b - math.sqrt(discriminant)) / (2*a)
        return root1, root2
    elif discriminant == 0:
        root = -b / (2*a)
        return root, root
    else:
        real_part = -b / (2*a)
        imaginary_part = math.sqrt(-discriminant) / (2*a)
        root1 = complex(real_part, imaginary_part)
        root2 = complex(real_part, -imaginary_part)
        return root1, root2

# Example usage:
a, b, c = 1, -3, 2
roots = find_roots(a, b, c)
print("The roots are:", roots)
\end{bflchatcode}
This program takes the coefficients $a$, $b$, and $c$ as input, computes the discriminant, and then
determines and returns the roots of the polynomial based on the value of the discriminant. If the
discriminant is negative, the roots are complex conjugates.
\end{bflchatbot}
\end{minipage}\hfill
\begin{minipage}[t]{0.49\linewidth}
\bflchatuser{Humm, can you make sure the code does not fail for all coefficients?}
\begin{bflchatbot}
To ensure the code does not fail for all coefficients, we should handle the special case where $a = 0$. In
this case, the polynomial becomes a linear equation, not a quadratic equation. Here's an updated version of
the program:
\begin{bflchatcode}
import math

def find_roots(a, b, c):
    if a == 0:
        if b == 0:
            if c == 0:
                return "Infinite solutions"
            else:
                return "No solution"
        else:
            return -c / b
    else:
        discriminant = b**2 - 4*a*c
        if discriminant > 0:
            root1 = (-b + math.sqrt(discriminant)) / (2*a)
            root2 = (-b - math.sqrt(discriminant)) / (2*a)
            return root1, root2
        elif discriminant == 0:
            root = -b / (2*a)
            return root, root
        else:
            real_part = -b / (2*a)
            imaginary_part = math.sqrt(-discriminant) / (2*a)
            root1 = complex(real_part, imaginary_part)
            root2 = complex(real_part, -imaginary_part)
            return root1, root2

# Example usage:
a, b, c = 1, -3, 2
roots = find_roots(a, b, c)
print("The roots are:", roots)
\end{bflchatcode}
This version handles the special case where $a = 0$ and ensures that the program works for all
coefficients.
\end{bflchatbot}
\end{minipage}
\caption{\textbf{A multi-turn conversation} about the roots of a second-degree polynomial.}
\label{fig:qual-roots}
\end{figure}

\begin{figure}[h!]
\footnotesize
\renewcommand{\bflchatcodesize}{\fontsize{6.8}{8}\selectfont}\renewcommand{\bflchatskip}{\smallskip}%
\tcbset{bflchatdense/.style={left=6pt, right=6pt, top=4pt, bottom=4pt}}
\begin{minipage}[t]{0.49\linewidth}
\bflchatuserwide{A train leaves at 9:40 and arrives at 13:15. How long is the trip in minutes?}
\begin{bflchatbot}[bflchatdense, equal height group=qualrow]
To find the duration of the train trip in minutes, we need to calculate the difference between the arrival
time and the departure time.

Departure time: 9:40 Arrival time: 13:15

First, let's convert both times to minutes past midnight:

9:40 = $(9 \times 60) + 40 = 540 + 40 = 580$ minutes\\
13:15 = $(13 \times 60) + 15 = 780 + 15 = 795$ minutes

Now, subtract the departure time from the arrival time:

$795 - 580 = 215$ minutes

So, the train trip is 215 minutes long.
\end{bflchatbot}
\end{minipage}\hfill
\begin{minipage}[t]{0.49\linewidth}
\bflchatuserwide{Write a Python function that checks whether a string is a palindrome, ignoring case and
punctuation.}
\begin{bflchatbot}[bflchatdense, equal height group=qualrow]
Here is a Python function that checks whether a string is a palindrome, ignoring case and punctuation:
\begin{bflchatcode}
import string

def is_palindrome(s):
    cleaned = ''.join(char.lower() for char in s if char.isalnum())
    return cleaned == cleaned[::-1]
\end{bflchatcode}
This function first removes all non-alphanumeric characters and converts the string to lowercase. It then
checks if the cleaned string is equal to its reverse. If it is, the string is a palindrome, and the function
returns True. Otherwise, it returns False.
\end{bflchatbot}
\end{minipage}

\bflchatuserwide{Write me a four-verse poem about the black forest.}
\begin{bflchatbot}[bflchatdense]
\begin{minipage}[t]{0.5\linewidth}\raggedright
In the hush of the night,\\
The black forest breathes deep.\\
Leaves cling like ancient fingers,\\
Whispers echo through the air.
\end{minipage}%
\begin{minipage}[t]{0.5\linewidth}\raggedright
Shadows dance across the floor,\\
Carrying secrets of the past.\\
No path leads, only silence calls,\\
To a place where the soul is still.
\end{minipage}
\end{bflchatbot}
\caption{\textbf{Short conversations} on math, code and creative writing.}
\label{fig:qual-short}
\end{figure}

\end{document}